\documentclass[10pt, letter, onecolumn]{arxiv}
\usepackage{kantlipsum, lipsum}
\usepackage{dm-colors}
\usepackage{amsmath}
\usepackage{pstricks, pst-node}
\usepackage{verbatim}
\usepackage{multirow}
\usepackage{array}
\usepackage{longtable}
\usepackage{pdflscape}
\usepackage{scalerel}
\usepackage{booktabs}
\usepackage{enumitem}
\usepackage{xspace}
\usepackage{bm}
\usepackage{bbm}
\usepackage{mathtools}
\usepackage{soul}
\usepackage{epsfig}
\usepackage{graphicx}
\usepackage{amssymb}
\usepackage{colortbl}
\usepackage{csquotes}
\usepackage{setspace}
\usepackage{colortbl}
\usepackage{bbding}
\usepackage{threeparttable}
\usepackage{tabularx,ragged2e}
\usepackage{placeins}
\usepackage{bbding}
\definecolor{darkpastelgreen}{rgb}{0.13, 0.55, 0.13}
\definecolor{darkpastelred}{rgb}{0.55, 0.13, 0.13}
\definecolor{mygray}{rgb}{1, 1, 1}
\usepackage{lmodern}
\usepackage[bottom]{footmisc}

\usepackage{nameref}
\usepackage{varioref}
\usepackage{amssymb}
\usepackage{pifont}
\usepackage{rotating}
\usepackage{graphicx}

\usepackage[pagebackref=false,breaklinks=false,%
            colorlinks=true,bookmarks=true,citecolor=ourdarkblue,%
            urlcolor=ourdarkblue,linkcolor=ourdarkblue]{hyperref}
\usepackage[noabbrev,capitalize]{cleveref}
\usepackage{etoc}
\usepackage{lineno}
\usepackage{algorithm}
\usepackage{makecell} 
\usepackage{algpseudocode}

\usepackage{amsmath}
\usepackage{thmtools}
\usepackage[most]{tcolorbox}
\usepackage{lmodern}

\declaretheoremstyle[
    spaceabove=6pt, spacebelow=6pt,
    headfont=\bfseries, headpunct={.}, headformat={\NAME\ \NUMBER},
    bodyfont=\normalfont,
    postheadspace=0.5em
]{promptstyle}

\tcolorboxenvironment{prompt}{
    colback=gray!10!,
    colframe=gray!75!,
    fonttitle=\bfseries,
    title=Prompt,
    boxrule=0.5pt,
    sharp corners,
    breakable
}

\graphicspath{{figures/}}
\definecolor{mygray}{rgb}{0.85, 0.85, 0.85}
\definecolor{midgreen}{rgb}{0.0, 0.75, 0.0}

\newcommand{\figref}[1]{Fig.~\ref{#1}}
\newcommand{\tabref}[1]{Tab.~\ref{#1}}

\newcommand{\modelname}{EHR-State\xspace}

\title{\Large{Modeling Longitudinal Patient States with an EHR World~Model}}

\author[1,$\ast$]{Zikun Wan}
\author[1,$\ast$]{Pengcheng Qiu}
\author[2,3,4,$\ast$]{Jiaen You}
\author[2]{Hanyong Sun}
\author[1]{Yanfeng Wang} 
\author[1]{Ya Zhang}
\author[1]{Weidi Xie}
\author[2,3,4]{Taihua Yang}
\author[1,$\dag$]{Chaoyi Wu}

\affil[1]{\normalsize Shanghai Jiao Tong University, Shanghai, China \authorcr
\vspace{0.1cm}}

\affil[2]{\normalsize Department of Liver Surgery, Renji Hospital, Shanghai Jiao Tong University School of Medicine, Shanghai, China \authorcr
\vspace{0.1cm}}

\affil[3]{\normalsize Shanghai Key Laboratory of Precision Gene Editing and Clinical Translation, Shanghai, China \authorcr
\vspace{0.1cm}}

\affil[4]{\normalsize Sino-German Gene and Cell Therapy Center, Renji Hospital, School of Medicine, Shanghai Jiao Tong University, Shanghai, China  \authorcr \vspace{0.1cm}}

\affil[$\ast$]{\normalsize Equal contributions\hspace{1cm}}
\affil[$\dag$]{\normalsize Corresponding author
\authorcr Zikun Wan: zikunwan@sjtu.edu.cn; Pengcheng Qiu: henrychur@sjtu.edu.cn \authorcr Jiaen You: 15306316071@sjtu.edu.cn Chaoyi Wu: wtzxxxwcy02@sjtu.edu.cn}

\begin{document}
\begin{abstract}
Medical world models offer a framework for representing evolving patient states and anticipating future clinical outcomes. Longitudinal electronic health records (EHRs) provide a rich foundation for this goal, but their long, irregular event sequences and heterogeneous measurements complicate patient-state modeling.
Here we introduce \textbf{\modelname, an EHR world model} with more than 1B parameters that learns transferable patient-state representations from longitudinal clinical event sequences. 
\modelname combines a semantics-aware event tokenizer with a causal Transformer to integrate longitudinal interventions and observations into a latent patient state. We train the model on MIMIC-IV and eICU in two stages, starting with self-supervised trajectory modeling and followed by multitask predictive learning.
We evaluate \modelname on 150 clinical tasks across five data sources with linear probing. \modelname achieves the highest AUROC on \textbf{110 tasks (73.3\%)} and matches or comes within 0.05 AUROC of the best comparator on \textbf{141 tasks (94.0\%)}. It leads in clinical outcome prediction in both MIMIC-IV and eICU and in predicting subsequent clinical measurements during routine monitoring and after medication administration in MIMIC-IV. The learned representations also generalize to three external settings, achieving a mean AUROC of 0.739 across 14 EHRSHOT tasks (vs.\ 0.683), 0.805 across 19 pediatric liver transplant markers (vs.\ 0.773), and 0.691 for serious adverse event prediction across nine oncology trials (vs.\ 0.684), each compared with the second-best model.

\end{abstract}

\maketitle


\section{Introduction}

Patient health is a complex, evolving system that can be observed only partially through clinical measurements collected at discrete time points.
Medical world models, which aim to jointly map longitudinal, multimodal patient observations and diverse treatment actions into a unified patient state representation, offer a promising paradigm to capture how patient health may evolve over time under different intervention strategies~\cite{noori2026world,MeWM,wang2026healthflux,SMB,EHR-WM,ClinJEPA,EHRWorld,PatientWM}. 
Building more faithful medical world models could advance medical AI from static prediction to forward-looking simulations of patient trajectories and treatment outcomes, underpinning applications such as digital twins~\cite{Delphi, DTGPT,medDreamer} and virtual trials~\cite{noori2026world}, paving the way for more personalized and precise care~\cite{DiagGym,SepsisAgent}.

\begin{figure}[!t]
\centering
\includegraphics[width=\linewidth]{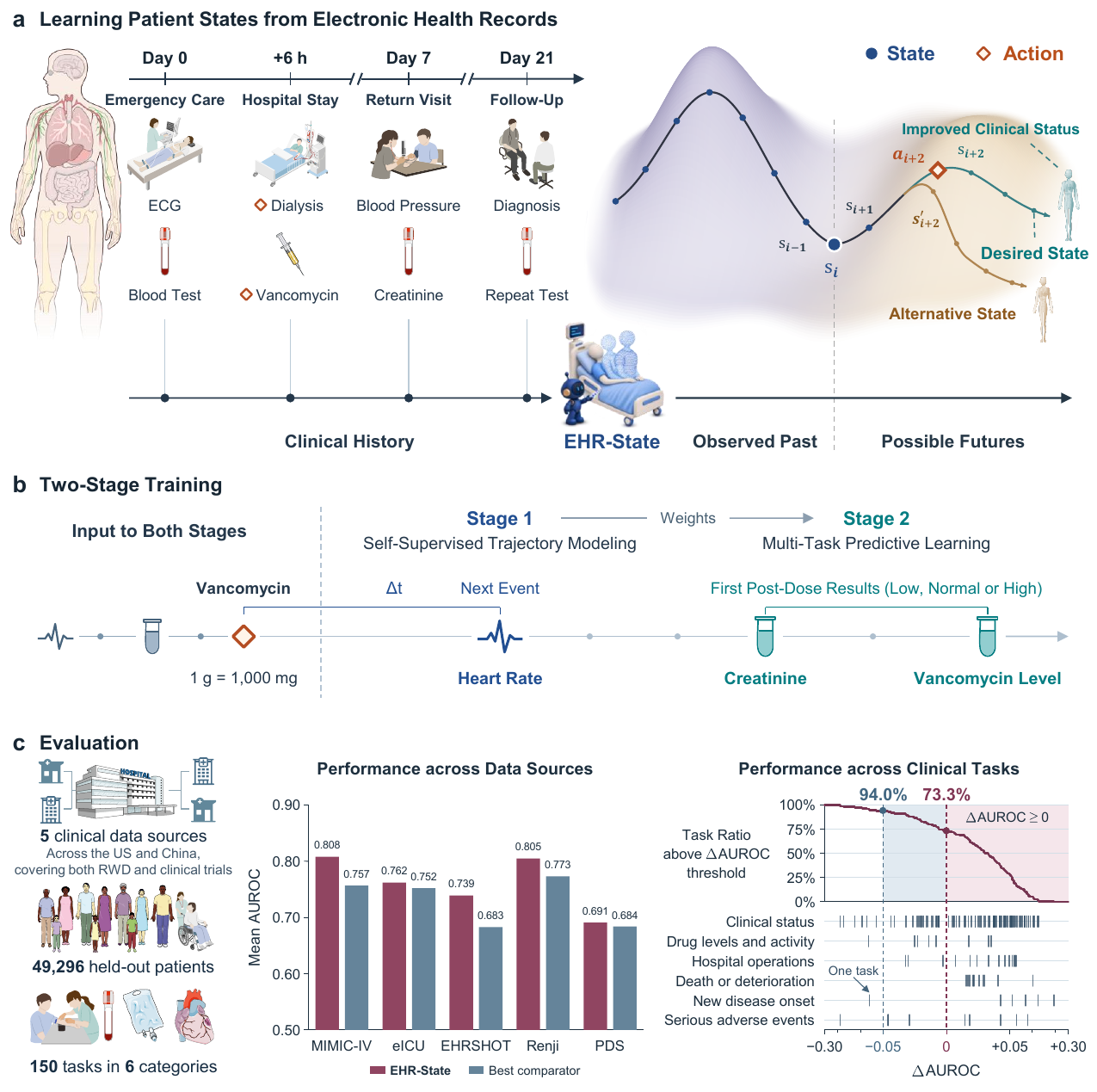}
\caption{\textbf{Overview of \modelname.}
\textbf{a}, Patient-state representations learned by the medical world model \modelname from longitudinal electronic health records to support predictions of patients' possible future trajectories. 
\textbf{b}, Two-stage training framework illustrated using a shared clinical history, comprising self-supervised trajectory modeling based on the natural temporal ordering of clinical events and multi-task predictive learning on diverse, clinically meaningful prediction targets.
\textbf{c}, Performance of \modelname relative to former best-performing comparators for each of 150 clinical prediction tasks spanning six categories and five data sources.}

\label{fig:teaser}
\end{figure}

Real-world longitudinal electronic health records (EHRs) are a rich source of data for developing such models~\cite{Delphi,Foresight,BEHRT,MedBERT,TransformerEHR,EHRSHOT}. They bring together diagnoses, treatments, and repeated measurements across successive encounters~\cite{jensen2012mining,heumos2024open}. Models trained on EHRs have shown promise in outcome prediction, future-event prediction, and time-to-event estimation~\cite{TransformerEHR,MedS-Bench,MOTOR, wornow2023shaky,porter,guo2026tokenization,mccann2026continuous,kirchler2026large}. Yet, learning reliable and generalizable patient-state representations from these records remains challenging:
\begin{itemize}[itemsep=6pt,parsep=3pt]
    \item \textbf{Semantics-losing event tokenization.}  To represent heterogeneous clinical events across modalities, prior models typically map event types and discretized values to tokens from a fixed vocabulary. This can obscure quantitative relationships between values and semantic links among measurements and interventions. Such representations may also limit generalization to centers with different coding practices or value distributions.

    \item \textbf{Overreliance on next-event prediction.} Most EHR models prioritize next-token prediction, leaving much of the supervision in patient trajectories underused, including mortality, longitudinal changes in continuous clinical measurements, and responses to interventions. The focus on the immediate next event may also limit the ability to capture longer-term health conditions.

\end{itemize}

To overcome these challenges, we introduce \modelname, an EHR world model with around 1 billion parameters that learns patient-state representations from longitudinal clinical histories.
Specifically, a semantics-aware event embedding layer encodes each clinical event's description, value, unit, and domain, preserving the semantic relationships between clinical items and the continuous nature of numerical values.
A temporal causal Transformer then integrates these event embeddings into a shared patient-state representation, using continuous-time positional encoding to capture irregular time intervals between events.

We train \modelname in two stages on records from $\sim$249,000 patients in MIMIC-IV~\cite{MIMIC_IV} and eICU~\cite{eICU}.
First, \textit{self-supervised trajectory modeling} combines next-event and interval prediction, future-value ranking, and value--unit equivalence learning to capture both short-term and long-term temporal dynamics and quantitative relationships among clinical events.
Second, \textit{multi-task predictive learning} extends the model beyond next-event prediction by jointly predicting clinical outcomes, the evolution of patient states, and patient responses to clinical interventions. This stage draws on $\sim$10.65 million training samples with $\sim$150 million target labels.

We evaluate \modelname on \textbf{150 clinical tasks across five data sources}, including predicting longitudinal clinical status (99 tasks), drug concentrations and activity (8 tasks), hospital operational endpoints (16 tasks), mortality and acute deterioration (12 tasks), risk of new disease onset (6 tasks), and serious adverse events in clinical trials (9 tasks).
Across the five data sources, the test cohorts comprise \textbf{49,296 patients}.
In addition to assessing in-domain performance on MIMIC-IV and eICU, we examine how well patient-state representations learned from US adult hospital records generalize to other populations and clinical settings.
The three external cohorts include patients receiving routine care at Stanford Medicine (EHRSHOT~\cite{EHRSHOT}), children followed longitudinally after liver transplantation at Renji Hospital in Shanghai, China, and participants in nine oncology trials from Project Data Sphere~\cite{PDS}.
We assess the final patient-state embeddings across these tasks using linear probing, with the representations kept frozen, to test their ability to capture transferable information about patient trajectories, treatment responses, and future health risks.

Our results show that \modelname performs well on in-domain benchmarks and generalizes to all three external settings. Across 150 clinical tasks, \modelname achieves the highest AUROC on \textbf{110 tasks (73.3\%)} and trails the best-performing comparator by no more than 0.05 on a further 31 tasks, bringing the total to \textbf{141 tasks (94.0\%)}.
In the two in-domain datasets, MIMIC-IV and eICU, \modelname achieves the highest mean AUROC and AUPRC for clinical outcome prediction.
In MIMIC-IV, it also leads on both metrics for predicting subsequent clinical measurements during routine monitoring and after medication administration.
The learned representations also transfer to three external settings.
At Stanford Medicine, \modelname achieves a mean AUROC of 0.739 across all 14 EHRSHOT tasks, compared with 0.683 for the second-best model (EHR-WM).
In our in-house pediatric liver transplant cohort, \modelname predicts postoperative laboratory abnormalities with a mean AUROC of 0.805 across 19 markers, compared with 0.773 for the second-best model (Clin-JEPA).
When adapted from real-world clinical records to nine oncology trials, \modelname achieves a mean AUROC of 0.691 for predicting serious adverse events by the next visit, compared with 0.684 for the second-best model (Clin-JEPA). These findings demonstrate that the patient-state representations learned by \modelname generalize well across diverse clinical prediction tasks, health systems, patient populations, and care settings, supporting the development of more reliable medical world models.

\makeatletter
\newcommand{\resultspanellabel}[2]{%
  \begingroup
  \edef\@currentlabel{\thefigure#2}%
  \label{fig:#1}%
  \endgroup}
\makeatother

\section{Results}

\subsection{Development of \modelname}

\textbf{\modelname} is a medical world model that encodes each patient's longitudinal EHR history, including both clinical observations and treatment actions, into a high-dimensional representation. This representation can support the simulation of diverse patient trajectories, for example by predicting subsequent clinical events, physiological measurements, and health outcomes. 

Formally, we denote a patient's clinical history observed up to prediction time $t$ as a chronologically ordered event sequence $\mathcal{S}_t=\{(t_1,e_1),\ldots,(t_N,e_N)\}$, where the event timestamps satisfy $t_1\le\cdots\le t_N\le t$. Each event $e_i$ recorded at timestamp $t_i$ is represented as
\begin{equation}
    e_i=(m_i,\,v_i,\,u_i,\,c_i),
\end{equation}
comprising a clinical item $m_i$, a value $v_i$, a unit $u_i$, and an OMOP~\cite{OMOP} domain $c_i$. The domain $c_i$ specifies the event category, such as a measurement, drug exposure, condition occurrence, or procedure occurrence. Clinical items $m_i$ retain their natural-language descriptions and span diverse EHR entries, including clinical observations, intervention actions, patient demographics, and visit details, such as heart rate for a measurement, heparin for a drug exposure, or computed tomography for a procedure. Values $v_i$, which may be numerical or free text depending on the event category, and units $u_i$ are recorded when applicable; otherwise, the corresponding fields are set to $\varnothing$. \modelname encodes the event sequence $\mathcal{S}_t$ into a shared patient-state representation:
\begin{equation}
\mathbf{s}_{t}=\Phi_{\mathrm{state}}(\mathcal{S}_t),
\end{equation}
where $\Phi_{\mathrm{state}}$ is a learnable neural encoder and $\mathbf{s}_{t}$ is the resulting patient-state embedding.
Our goal is to train the encoder to learn representations that capture patient-state dynamics and distinguish changes in patient trajectories as new interventions are introduced or observations become available, thereby enabling more accurate predictions of future patient states across diverse clinical tasks.

In model design, \modelname comprises a semantics-aware event embedding layer and a temporal sequence fusion Transformer. 
Rather than relying on discrete EHR coding vocabularies, we embed heterogeneous patient events spanning measurements, medications, diagnoses, procedures, and clinical encounters, preserving both the semantic information in event descriptions and the quantitative relationships between values expressed in different units. We then use a causal Transformer to integrate all observations and interventions up to the prediction time into a single latent patient state. Continuous-time positional encoding is adopted to capture the ordering and irregular time intervals between events. 
We trained \modelname in two stages on records from 248,913 patients in MIMIC-IV and eICU.
First, self-supervised trajectory modeling combined event and interval prediction, future-value ranking, and value--unit equivalence learning to capture temporal dynamics and quantitative relationships between events.
Next, multi-task predictive learning used 10.65 million training samples derived from longitudinal records of 248,769 patients. Each sample paired the clinical history available at a given prediction time with one or more target labels. These tasks covered clinical outcomes, the evolution of patient health during routine monitoring, and patient responses to treatment across diverse clinical settings.
Further details are provided in the \nameref{sec:training_cohorts}, \nameref{sec:architecture}, and \nameref{sec:two_stage_training} subsections of Methods.

\subsection{Overview of the Evaluation Protocol}\label{sec:evaluation_overview}

\begin{figure}[!t]
    \centering
    \includegraphics[width=\linewidth,height=0.78\textheight,keepaspectratio]{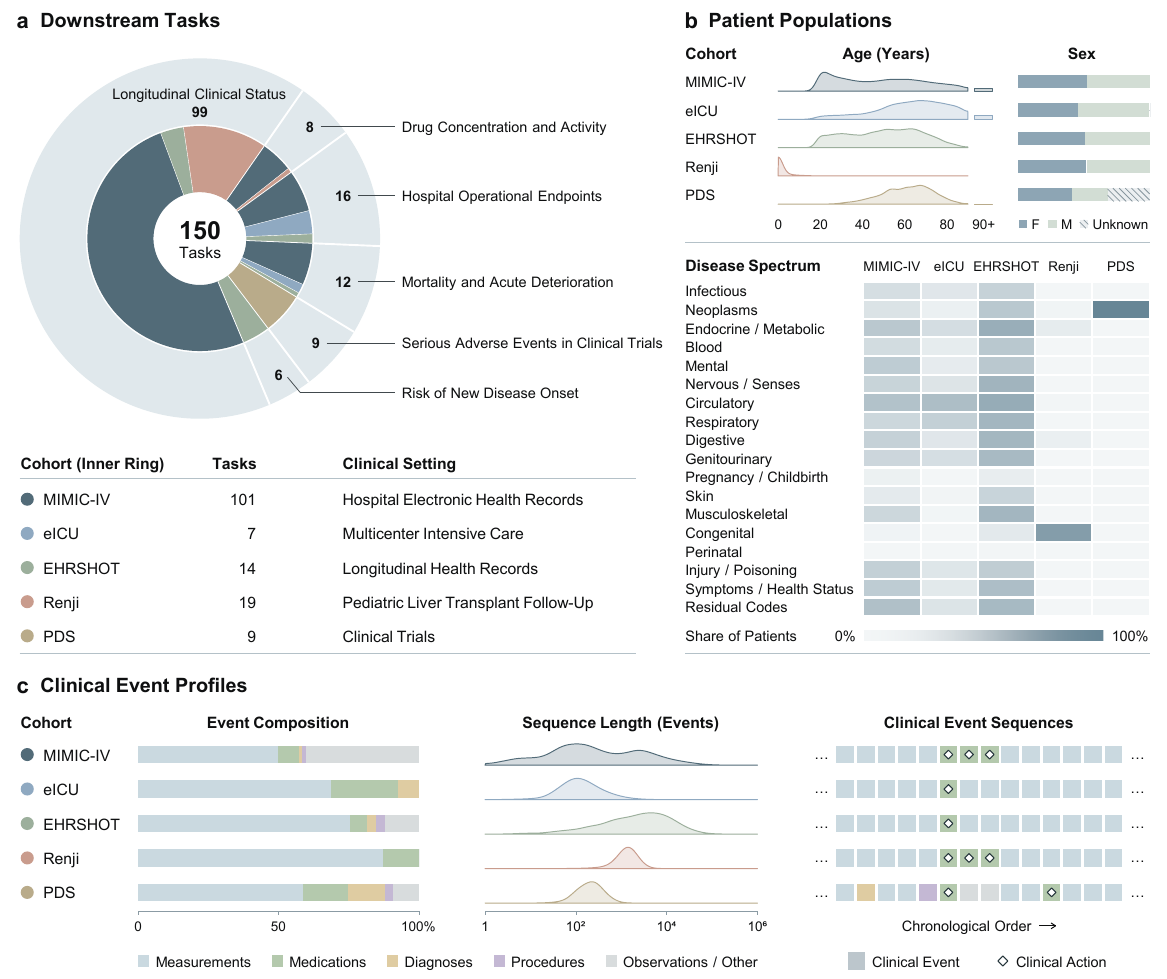}
    \caption{\textbf{Evaluation tasks, patient populations and clinical event profiles.}
    \textbf{a}, Prediction targets and task counts across five clinical data sources. The 150 tasks assess the model's ability to predict longitudinal clinical status (99 tasks), drug concentration and activity (8), hospital operational endpoints (16), mortality and acute deterioration (12), risk of new disease onset (6), and serious adverse events in clinical trials (9). MIMIC-IV contributes 101 tasks, eICU contributes 7, EHRSHOT contributes 14 of its 15 tasks, and pediatric liver transplant follow-up contributes 19. Each of the nine oncology trials contributes one task for predicting a serious adverse event by the next visit.
    \textbf{b}, Age, sex and disease distributions across the five source populations.
    \textbf{c}, Clinical event composition, sequence length distributions and examples of ordered event sequences for each cohort.}
    \label{fig:figure2}
\end{figure}

We evaluated \modelname on five distinct clinical data sources: MIMIC-IV, eICU, EHRSHOT, Renji Hospital, and Project Data Sphere. Since MIMIC-IV and eICU were used for model training, their held-out test sets represent in-domain evaluation, while the remaining three sources represent out-of-domain generalization evaluation. The clinical characteristics of these data sources are summarized below:
\begin{itemize}[itemsep=6pt,parsep=3pt]
    \item \textbf{MIMIC-IV}~\cite{MIMIC_IV} contains de-identified emergency, inpatient, and intensive care records from Beth Israel Deaconess Medical Center in Boston, United States, collected between 2008 and 2022. We applied patient-level partitioning across all datasets, yielding 30,288 held-out patients in MIMIC-IV.
    \item \textbf{eICU}~\cite{eICU} contains de-identified intensive care records from multiple hospitals across the United States, collected between 2014 and 2015. Its held-out test split contains 15,050 patients.
    \item \textbf{EHRSHOT}~\cite{EHRSHOT} contains longitudinal electronic health records from Stanford Medicine, capturing structured clinical events across a broad range of care settings rather than being restricted to the ICU or emergency department. Its official test split contains 2,052 held-out patients.
    \item \textbf{Renji Hospital} contributed an in-house cohort of pediatric liver transplant recipients followed longitudinally after surgery in Shanghai, China, capturing postoperative laboratory monitoring and post-transplant medication records. Patient-level partitioning yielded 809 held-out test patients, representing a cross-age and cross-regional evaluation setting.
    \item \textbf{Project Data Sphere}~\cite{PDS} provided patient-level data from completed oncology clinical trials, with follow-up visits scheduled according to trial protocols. We included control-arm participants from nine Phase III trials, with patient-level partitioning yielding 1,097 held-out test participants from hundreds of clinical sites across more than 50 countries. This cohort enabled external evaluation using protocol-driven clinical trial data, complementing evaluation on real-world data.
\end{itemize}
Together, the test cohorts comprise 49,296 held-out patients, as shown in Extended Data Fig.~\ref{fig:ed-cohorts}b and Supplementary Table~\ref{tab:cohort_partitions}. They span multiple medical centers in the United States and China as well as clinical trial sites across more than 50 countries, encompassing diverse clinical populations and care settings, including general adult, intensive-care, oncology, and pediatric populations, as well as routine care and controlled clinical trials. The five data sources also differed in patient demographics, disease distributions, clinical event composition and sequence length (Fig.~\ref{fig:figure2}b,c). Measurements accounted for 49.7\% of recorded events in MIMIC-IV and 87.4\% in Renji, while the median number of events per sequence ranged from 120 in eICU to 2,486 in EHRSHOT. More details about cohort curation and patient-level partitions can be found in the \nameref{sec:benchmark_curation} subsection of Methods.

\noindent\textbf{Evaluation tasks.} Based on a synthesis of prior work~\cite{EHRSHOT,EHR_Bench,GenHPF}, we curated 150 clinical world-model-related predictive tasks from these five data sources, each targeting a specific clinical event or outcome (Fig.~\ref{fig:figure2}a). These covered longitudinal clinical status (99 tasks, such as predicting the next albumin or platelet count status), drug concentration and activity (8, such as tacrolimus levels), hospital operational endpoints (16, such as readmission or prolonged stay), mortality and acute deterioration (12), risk of new disease onset (6, such as acute myocardial infarction or pancreatic cancer) and serious adverse events by the next trial visit (9, one per trial). Further details about the tasks, including their endpoints and prediction windows, are provided in the \nameref{sec:benchmark_curation} subsection and Supplementary Data~1\footnote{The supplementary data is provided in \label{fn:suppdata1}\href{https://github.com/MAGIC-AI4Med/EHR-State/blob/main/supplementary/Supplementary_Data_1.xlsx}{Supplementary Data~1.}}.

\noindent\textbf{Evaluation settings.}
Following the frozen-encoder evaluation paradigm widely adopted in joint-embedding predictive architectures~\cite{Assran_2023_CVPR,bardes2024revisiting,assran2025v} and medical world models~\cite{SMB,EHR-WM,ClinJEPA}, we used linear probing to assess how readily clinically relevant information could be extracted from the learned patient representations.
For each task, we froze the encoder and fitted a regularized linear classifier using the labeled training split.
We applied the same protocol to all pretrained models to enable a consistent comparison of their patient representations.
We selected the hyperparameters based on the validation split and reported AUROC and AUPRC on the held-out test split.

For in-domain evaluation, we compared \modelname with two tabular machine learning models (LightGBM~\cite{lightgbm} and logistic regression), two recurrent models (LSTM~\cite{LSTM} and GRU-D~\cite{GRUD}), the sequence model PORTER~\cite{porter}, and three other world models (Clin-JEPA~\cite{ClinJEPA}, SMB-Structure~\cite{SMB}, and EHR-WM~\cite{EHR-WM}).
For external evaluation, we compared all four world models.
The tabular and recurrent models were trained directly on each task.
Further details on each comparator and its training procedure are provided in the \nameref{sec:baseline_methods} subsection.

\subsection{Forecasting Patient Trajectories in MIMIC-IV and eICU}

\begin{figure}[!ht]
    \centering
    \includegraphics[width=\linewidth,height=0.78\textheight,keepaspectratio]{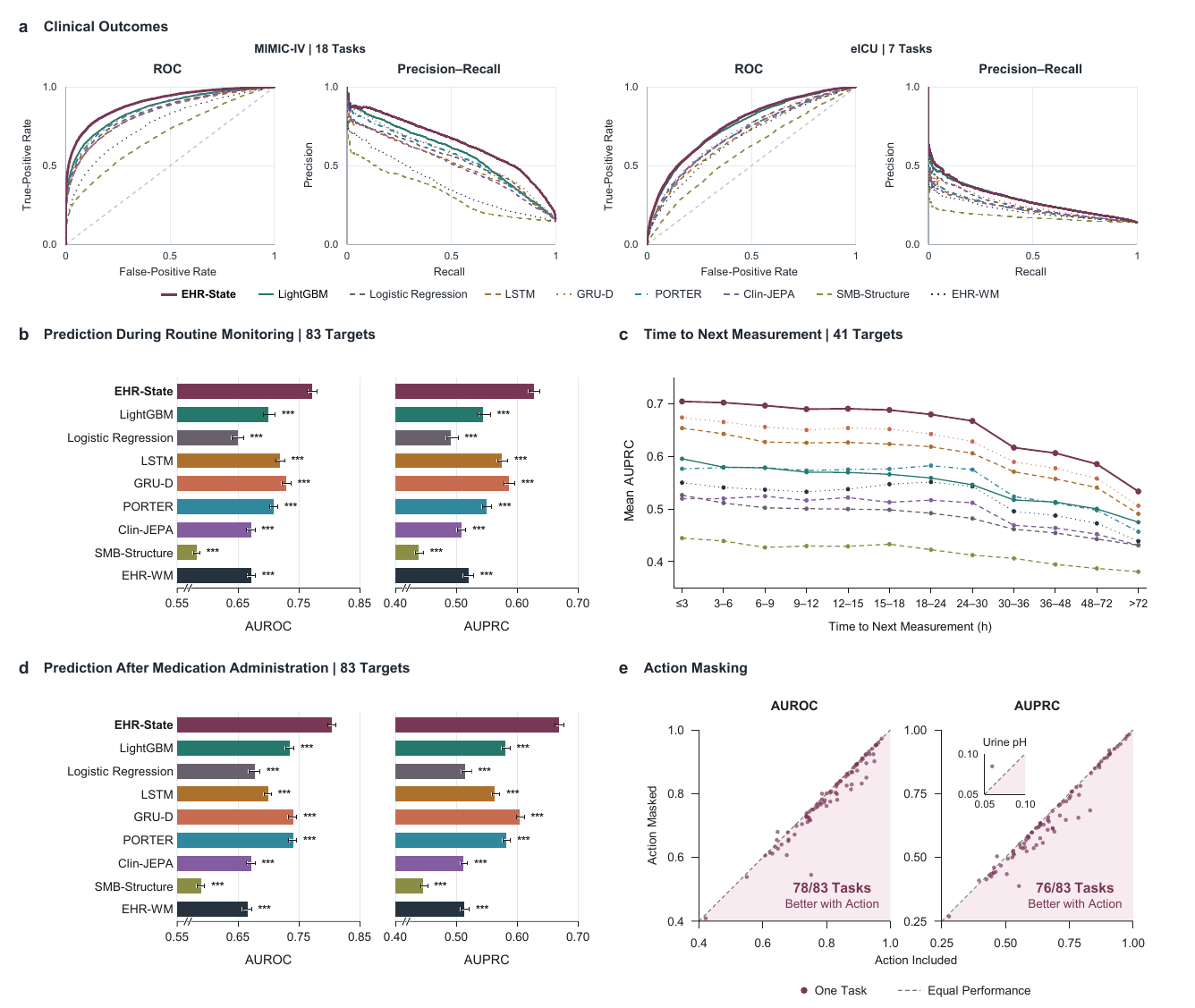}
    \caption{\textbf{Prediction of clinical outcomes and subsequent measurements during routine monitoring and after medication administration.}
    \textbf{a}, Task-averaged ROC and precision--recall curves across 18 MIMIC-IV and 7 eICU clinical outcome tasks for \modelname and eight comparator models.
    \textbf{b}, Mean AUROC and AUPRC across 83 MIMIC-IV tasks predicting the status of the next measurement during routine monitoring.
    \textbf{c}, Mean AUPRC for 41 measurement targets, stratified across 12 time-to-next-test intervals ranging from $\le 3$~h to $> 72$~h.
    \textbf{d}, Mean AUROC and AUPRC across the same 83 MIMIC-IV tasks predicting the status of the first measurement after medication administration.
    \textbf{e}, Task-level AUROC and AUPRC comparisons across the 83 post-medication prediction tasks with the recorded medication event included or masked. The axes show task-level scores under the two conditions, and the diagonal line indicates equal performance with and without the medication event.}
    \label{fig:figure3}
    \resultspanellabel{clinical-outcomes}{a}
    \resultspanellabel{observation-labs}{b}
    \resultspanellabel{time-to-test}{c}
    \resultspanellabel{medication-labs}{d}
    \resultspanellabel{medication-masking}{e}
\end{figure}

We first evaluated \modelname on held-out patients from MIMIC-IV and eICU to examine whether a shared patient-state representation could support predictions across diverse clinical scenarios (Fig.~\ref{fig:figure3}).
The 108 in-domain tasks included 25 clinical outcome prediction tasks spanning mortality, readmission, and other hospital outcomes (18 in MIMIC-IV and 7 in eICU).
In MIMIC-IV, we further assessed the ability to predict subsequent measurements for the same 83 targets during routine monitoring and after medication administration. For 60 targets, we predicted whether the next measurement would be low, normal or high. For the remaining 23 targets, we distinguished normal from high values. Each target counted once in the overall evaluation, with its performance averaged equally across the two prediction settings.
We also examined whether predictive gains persisted across disease systems and scenarios~(Extended Data Fig.~\ref{fig:ed-disease}).

\noindent\textbf{Learned patient states capture acute clinical outcomes.}
Across the 25 clinical outcome tasks, \modelname achieved the highest task-averaged AUROC and AUPRC in both two cohorts~(Fig.~\ref{fig:figure3}a), outperforming all competing world models and end-to-end baselines. In MIMIC-IV, mean AUROC and AUPRC of \modelname were 0.901 and 0.647, compared with 0.863 and 0.579 for the second-best model (LightGBM). In eICU, the corresponding scores were 0.762 and 0.285 for \modelname and 0.752 and 0.283 for LightGBM. At the individual task level, \modelname achieved the highest AUROC on 21 of the 25 tasks and the highest AUPRC on 18 clinical outcome prediction tasks (Supplementary Section~\ref{app:benchmarks_details}).

\noindent\textbf{Patient states forecast upcoming laboratory status across intervals exceeding 72 hours.}
Across 83 prediction tasks during routine monitoring in MIMIC-IV, \modelname forecasted the status of the next measurement with a mean AUROC of 0.772 and AUPRC of 0.627, compared with 0.729 and 0.586 for the strongest comparator. Both metrics exceeded those of all eight comparators (all Holm-adjusted $P < 0.001$, Fig.~\ref{fig:figure3}b). In Fig.~\ref{fig:figure3}c, we further evaluated how prediction performance varied with the time to the next measurement. 
We focused on 41 targets with longitudinal measurement records spanning 12 prediction intervals (from $\leq$3~h to $>$72~h, as shown in the figure), each with at least 20 test samples in every interval. Across all intervals, \modelname consistently achieved the highest mean AUPRC, decreasing from 0.704 at $\leq$3~h to 0.533 at $>$72~h. Even at intervals exceeding 72~h, its mean AUPRC exceeded that of Clin-JEPA (0.520) and SMB-Structure (0.445) for measurements obtained within 3~h. These results suggest that \modelname also captures information about patients' health status over relatively long time horizons.

\noindent\textbf{Intervention-informed patient states forecast subsequent test results.}
Across 83 tasks in MIMIC-IV involving the prediction of patients' test results following medication administration, \modelname achieved a mean AUROC of 0.805 and a mean AUPRC of 0.669, outperforming the strongest baselines for each metric (PORTER for AUROC and GRU-D for AUPRC) by 6.4 and 6.5 percentage points, respectively. The gains were significant against all eight comparators for both metrics (all Holm-adjusted $P < 0.001$, Fig.~\ref{fig:figure3}d). To assess whether treatment action information helps \modelname predict the next measurement, we compared predictions with the recorded medication administration included or masked, keeping the rest of each patient's event sequence unchanged~(Fig.~\ref{fig:figure3}e). After masking medication administration, AUROC decreased for 78 of 83 tasks (94.0\%) and AUPRC decreased for 76 of 83 tasks (91.6\%). The mean AUROC fell from 0.805 to 0.787, and the mean AUPRC fell from 0.669 to 0.646. These results suggest that, as a world model, \modelname can leverage treatment action information to refine its predictions of patients' future states.

\noindent\textbf{Predictive gains persist across disease systems and critical-illness cohorts.}
To test whether cohort-wide performance reflected within-disease discrimination rather than baseline differences across conditions, we stratified evaluation by eight major disease groups and two representative critical illnesses (Extended Data Fig.~\ref{fig:ed-disease}). In MIMIC-IV, \modelname achieved the highest mean AUROC across all eight disease groups for clinical outcomes and subsequent measurements during routine monitoring and after medication administration (Extended Data Fig.~\ref{fig:ed-disease}a,c,d). In eICU, \modelname outperformed all sequence and world-model baselines across all eight admission diagnosis groups and led LightGBM in three groups, whereas LightGBM led in neurologic, respiratory, gastrointestinal, trauma, and musculoskeletal and skin admissions (Extended Data Fig.~\ref{fig:ed-disease}b). Within patients with sepsis or acute respiratory failure in MIMIC-IV, \modelname led in-hospital mortality, white blood cell count and arterial blood-gas ($\mathrm{pO_2}$ and $\mathrm{pCO_2}$) predictions while remaining competitive with recurrent and sequence baselines on platelet and ICU outcome tasks (Extended Data Fig.~\ref{fig:ed-disease}e,f).

\subsection{Generalization to an External Health System with EHRSHOT}

\begin{figure}[!t]
    \centering
    \includegraphics[width=\linewidth,height=0.78\textheight,keepaspectratio]{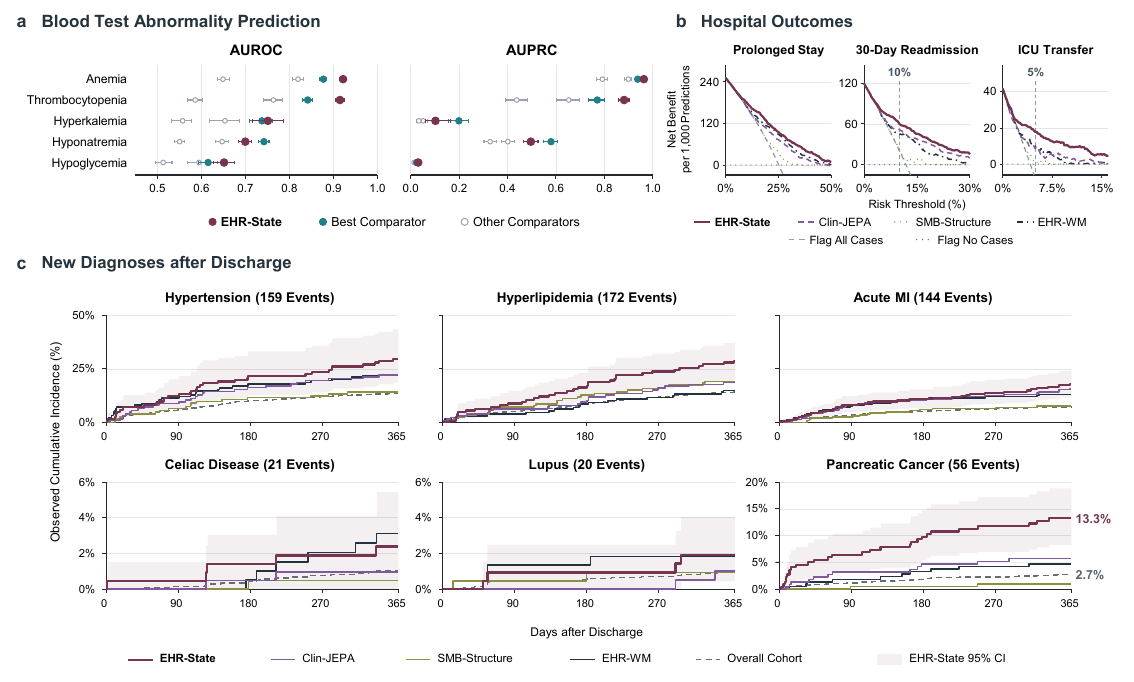}
    \caption{\textbf{External evaluation of frozen patient states on EHRSHOT.}
    \textbf{a}, AUROC and AUPRC for predicting blood test abnormalities across five EHRSHOT tasks for \modelname and three competing patient world models.
    \textbf{b}, Decision curve analysis comparing net clinical benefit across threshold probabilities for prolonged length of stay, 30-day readmission and ICU transfer in EHRSHOT.
    \textbf{c}, Observed 1-year cumulative incidence of six newly diagnosed conditions among the highest-risk 10\% of hospital discharges identified by each model relative to the overall cohort. The event number in the figure denotes all the eligible discharges in the test set for each condition, instead of the 10\% selected ones.}
    \label{fig:figure4}
    \resultspanellabel{ehrshot-labs}{a}
    \resultspanellabel{ehrshot-diagnoses}{c}
\end{figure}

For real-world clinical deployment, models trained at a subset of centres must generalize robustly to external centres and across care settings, from hospitalization to post-discharge follow-up.
We therefore evaluated \modelname on longitudinal health records from an external centre, Stanford Medicine (EHRSHOT), across 14 tasks spanning three clinical needs: warning clinicians of upcoming blood-count, electrolyte or glucose abnormalities to guide timely retesting or treatment (5 longitudinal clinical status prediction tasks); identifying inpatients at risk of ICU transfer, prolonged stay or readmission to inform closer monitoring and discharge planning (3 hospital-outcome tasks); and flagging patients at discharge for earlier screening and follow-up of serious new conditions over the following year (6 diagnosis tasks). 

For the five longitudinal clinical status prediction tasks, we grouped the three abnormal classes into a single positive class to formulate {binary classification tasks}. For each task, we selected the strongest comparator separately for AUROC and AUPRC. Across the five tasks (Supplementary Table~\ref{tab:ehrshot_tasks}), \modelname achieved a mean {four-class} macro-AUROC of 0.774, compared with 0.743 for the second-best model, EHR-WM (Supplementary Data~2\footnote{The supplementary data is provided in \label{fn:suppdata2}\href{https://github.com/MAGIC-AI4Med/EHR-State/blob/main/supplementary/Supplementary_Data_2.xlsx}{Supplementary Data~2.}}). As shown in Fig.~\ref{fig:figure4}a, \modelname ranked first among the four world models on four of five tasks by AUROC and on three by AUPRC. The largest gain was for thrombocytopenia, with an AUROC of 0.915 and an AUPRC of 0.882, compared with 0.842 and 0.771 for the strongest comparator.

For the three hospital-outcome tasks, we used decision curve analysis to compare model-based alerts with two reference strategies that flag all eligible cases or none, as shown in Fig.~\ref{fig:figure4}b. The metric, net benefit~\cite{vickers2006decision}, measures the number of correctly identified cases per 1,000 predictions after accounting for the cost of false alarms. At risk thresholds near 10\% for 30-day readmission and 5\% for ICU transfer, \modelname achieved the highest net benefit of the four world models. For both outcomes, the gain over the strongest comparator was equivalent to approximately 8 additional true-positive identifications per 1,000 predictions after accounting for the harm of false positives. For prolonged length of stay, net benefit was similar across models at low risk thresholds, but \modelname achieved the highest net benefit across thresholds from 10\% to 50\%.

Lastly, as shown in Fig.~\ref{fig:figure4}c, for each of the six diagnosis tasks, we selected the 10\% of discharges with the highest predicted risk for each model independently. We then tracked the observed cumulative incidence, defined as the proportion of patients diagnosed with the condition by each time point after discharge.
Across all six conditions, the 1-year cumulative incidence in the high-risk groups identified by \modelname was 2 to 5 times as high as that in the overall cohort. The largest difference was observed for pancreatic cancer (13.3\% versus 2.7\%, 4.9-fold), followed by acute myocardial infarction (18.1\% versus 7.2\%, 2.5-fold). \modelname identified the group with the highest observed incidence for five of the six conditions, with EHR-WM leading by a small margin for celiac disease (3.1\% versus 2.4\%).

Together, these results demonstrate that \modelname generalizes beyond its training distribution. In EHRSHOT, the patient representations not only helped anticipate near-term clinical events such as blood test abnormalities and ICU transfer but also captured information about the risk of new diagnoses over the following year.

\subsection{Cross-Age and Cross-Region Transfer to the Renji Cohort}

\begin{figure}[t]
    \centering
    \includegraphics[width=\linewidth,height=0.78\textheight,keepaspectratio]{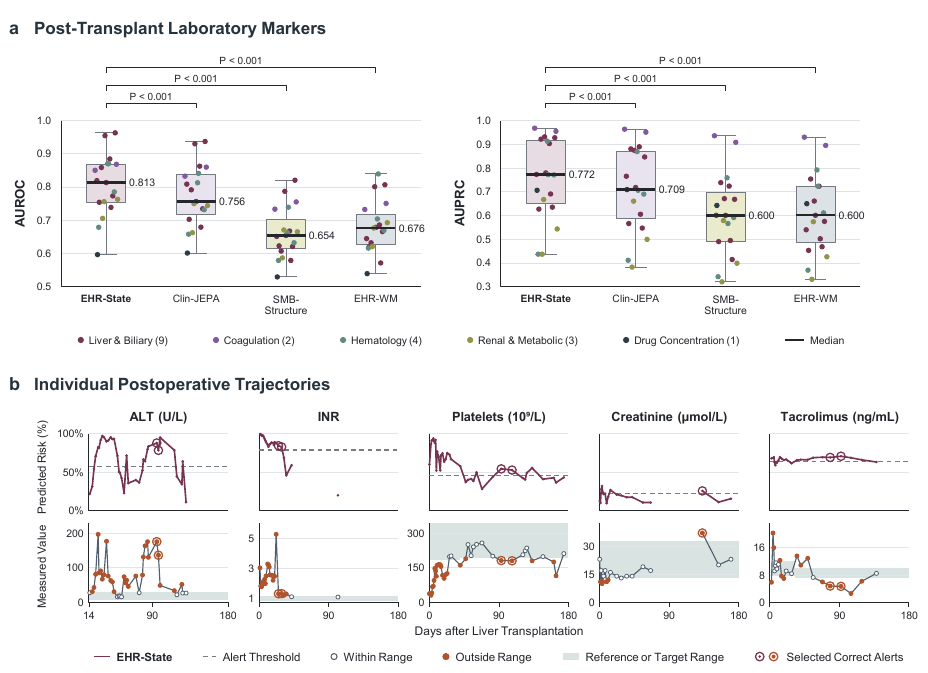}
    \caption{\textbf{Laboratory abnormalities after pediatric liver transplantation in the Renji cohort.}
    \textbf{a}, Distribution of AUROC and AUPRC across 19 laboratory markers spanning five clinical domains in the Renji pediatric liver transplantation cohort.
    \textbf{b}, Longitudinal predicted abnormality probabilities (top) and observed laboratory measurements (bottom) over 180 postoperative days in five transplant recipients.}
    \label{fig:figure5}
    \resultspanellabel{renji-markers}{a}
\end{figure}

To further assess the generalizability of \modelname, we tested whether our patient representations learned from common inpatient populations in the United States could support longitudinal monitoring of pediatric patients after liver transplantation in China. 
Our in-house cohort at Renji Hospital in Shanghai comprised 4,042 pediatric liver transplant recipients, of whom 809 were held out for testing.
With the encoder frozen, we fitted linear classifiers to predict whether laboratory measurements obtained several days later would fall outside the age- and sex-specific reference intervals or, for drug concentrations (primarily tacrolimus), the applicable therapeutic target ranges, using measurements and medication administration records available up to each prediction time point.
We evaluated these predictions during the first year of postoperative follow-up.
The 19 markers spanned liver and biliary function, coagulation, hematology, renal and metabolic status, and therapeutic drug monitoring.
These predictions could help clinicians plan postoperative medication regimens, individualize follow-up intervals, and adjust drug dosages.

As shown in Fig.~\ref{fig:figure5}a, each point in the figure represents one laboratory marker, with colors indicating clinical domains. For example, the two purple points for each model correspond to prothrombin time and the international normalized ratio. \modelname achieved the highest AUROC and AUPRC for 18 of the 19 markers. Median AUROC and AUPRC reached 0.813 and 0.772, respectively, compared with 0.756 and 0.709 for the strongest comparator, Clin-JEPA. The sole exception was tacrolimus concentration, for which Clin-JEPA achieved slightly higher AUROC (0.601 versus 0.596) and AUPRC (0.709 versus 0.706). Overall, results synthesized across the 19 markers favored \modelname over each comparator in both AUROC and AUPRC (all Holm-adjusted $P < 0.001$).

Five recipients' trajectories shown in Fig.~\ref{fig:figure5}b illustrate how predictions changed over 180 days of postoperative follow-up. The examples show alanine aminotransferase, international normalized ratio, platelet count, creatinine and tacrolimus concentration. Using only the clinical history available before each test date, \modelname estimated the probability that the subsequent measurement would be abnormal. Paired circles highlight selected cases in which the predicted risk (top) exceeded the marker-specific alert threshold and the corresponding measured value (bottom) fell outside the applicable reference or target range. Thresholds were selected on the validation set using Youden's index. For example, on postoperative day~93, the predicted risk of an abnormal platelet count was 54.3\%, exceeding the alert threshold of 46.2\%. The observed platelet count was $181\times 10^9$/L, below the lower reference limit of $190\times 10^9$/L.

What constitutes an abnormal laboratory result in children often depends on their age and sex. Yet representations learned from adult hospital records remained informative under these pediatric criteria. The Renji experience illustrates how hospitals could adapt a pretrained medical world model to their own patient populations and clinical practices using locally labeled data.

\subsection{Adapting Models from Real-World EHRs to Controlled Clinical Trials}

\begin{figure}[t]
    \centering
    \includegraphics[width=\linewidth,height=0.78\textheight,keepaspectratio]{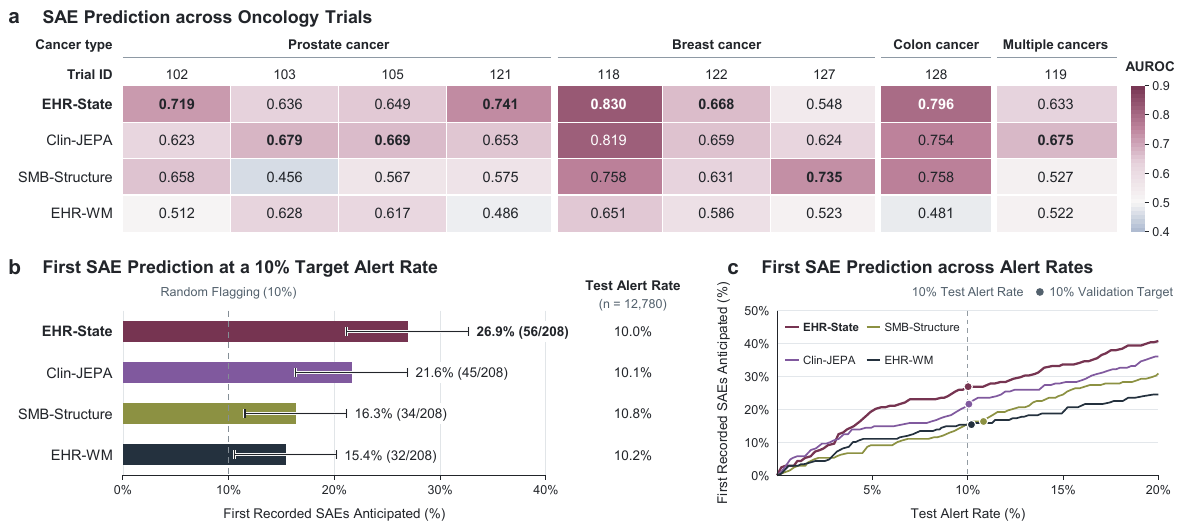}
    \caption{\textbf{Prediction of serious adverse events in nine oncology trials.}
    \textbf{a}, In five of nine trials, \modelname achieved the highest AUROC for predicting serious adverse events (SAEs) by the next visit.
    \textbf{b}, Capture of first recorded SAEs ($n = 208$) using trial- and model-specific thresholds targeting a 10\% alert rate on the validation set.
    \textbf{c}, Proportion of first recorded SAEs anticipated as a function of the proportion of test visit intervals flagged.}
    \label{fig:figure6}
    \resultspanellabel{trial-sae-capture}{b}
\end{figure}

Finally, we tested whether representations learned from real-world health records could generalize to the controlled setting of clinical trials, using data from nine multicenter Phase~III oncology trials available through Project Data Sphere. The cohort comprised 11,004 control-arm participants from more than 50 countries, of whom 1,097 were held out for testing. The trials encompassed diverse clinical settings, including adjuvant chemotherapy, hormonal therapy, management of bone metastases and prevention of venous thromboembolism during chemotherapy. In each trial, we used the clinical event history available at each visit to predict whether a serious adverse event (SAE) would occur by the next observed visit.

\modelname achieved the highest mean AUROC across trials (0.691 versus 0.684 for Clin-JEPA) and ranked first in five of nine trials (Fig.~\ref{fig:figure6}a). Its two highest AUROCs were observed in a breast cancer trial comparing sequential and concurrent docetaxel administration (Trial~118, 0.830) and a colon cancer trial evaluating the addition of oxaliplatin to adjuvant chemotherapy (Trial~128, 0.796). Performance also varied across trials within the same cancer type. In another trial of adjuvant chemotherapy for node-positive breast cancer (Trial~127), which evaluated the addition of docetaxel, \modelname achieved an AUROC of 0.548 compared with 0.735 for the best-performing model, SMB-Structure.

We next evaluated how effectively the models could provide early warning of a participant's first SAE. At each visit, the model assessed the risk of an SAE before the next visit. We counted a first SAE as anticipated if it occurred in an interval that the model had flagged as high risk at the preceding visit. For each trial and model, we used the validation set to select a threshold targeting a 10\% alert rate. As shown in Fig.~\ref{fig:figure6}b, on the test set, \modelname flagged 1,281 of 12,780 visit intervals (10.0\%) and anticipated 56 of 208 first recorded SAEs (26.9\%, trial-stratified patient-bootstrap 95\% CI 21.2--32.7\%). This was approximately 2.7 times the share expected under random flagging. At a similar alert rate, Clin-JEPA flagged 1,286 intervals (10.1\%) and anticipated 45 first SAEs (21.6\%). Thus, \modelname anticipated 24.4\% more first SAEs than Clin-JEPA. \modelname also anticipated 1.75 times as many first SAEs as EHR-WM (32 events, 15.4\%) and 1.65 times as many as SMB-Structure (34 events, 16.3\%), which flagged 10.2\% and 10.8\% of test intervals, respectively.

We also evaluated performance across different target alert rates on the validation set (Fig.~\ref{fig:figure6}c). At rate of 5\%, 10\% and 15\%, \modelname anticipated the largest share of first SAEs, reaching 19.2\%, 26.9\% and 33.7\%, respectively. Clin-JEPA anticipated more first SAEs at lower target alert rates of 1--3\%.
Together, these findings suggest that patient representations learned from routine clinical records can transfer to controlled oncology trials, supporting the early identification of serious adverse events across diverse clinical settings.

\subsection{Ablation Study}

\begin{figure}[t]
    \centering
    \includegraphics[width=\linewidth]{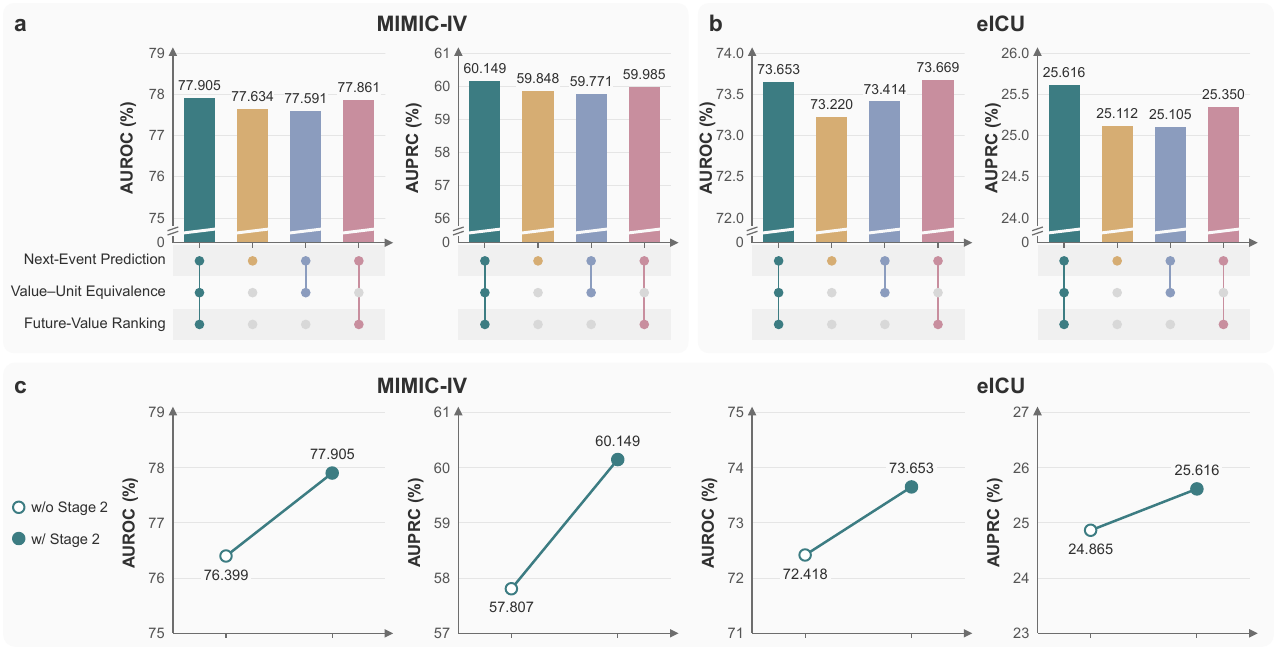}
    \caption{\textbf{Contributions of training objectives to patient trajectory prediction.}
    \textbf{a,b}, Mean AUROC and AUPRC after multi-task predictive learning for four combinations of self-supervised pretraining objectives.
    \textbf{c}, Mean AUROC and AUPRC before and after multi-task predictive learning for the model pretrained with all three objectives in MIMIC-IV (left) and eICU (right).
    Results are averaged across 101 MIMIC-IV tasks (\textbf{a,c}) and 7 eICU clinical outcome tasks (\textbf{b,c}).}
    \label{fig:figure7}
\end{figure}

To assess the contribution of the two numerical objectives to clinical prediction, we omitted {`future-value ranking'}, {`value--unit equivalence'} or both from self-supervised pretraining. All four variants of \modelname retained next-event and interval prediction and were trained from the same initialization for 1,000 updates per stage. We evaluated the frozen patient representations by linear probing at the end of each stage.

Pretraining with all three objectives yielded the highest mean AUPRC in both cohorts after multi-task predictive learning (Fig.~\ref{fig:figure7}a,b). Removing either numerical objective reduced mean AUPRC, with a larger reduction after removing {`future-value ranking'} (0.38 and 0.51 percentage points in MIMIC-IV and eICU, respectively) than after removing {`value--unit equivalence'} (0.16 and 0.27 percentage points). Adding {`value--unit equivalence'} alone did not improve mean AUPRC, suggesting that its benefit depends on its combination with {`future-value ranking'}. One possible explanation is that equivalence learning alone may overly constrain the embeddings, limiting their sensitivity to subtle changes in measurement values. Overall, these results suggest that {`future-value ranking'} provides the primary numerical supervision, while {`value--unit equivalence'} offers complementary benefits when used jointly.

We also examined whether multi-task predictive learning further improved clinical prediction beyond self-supervised pretraining. For \modelname pretrained with all three objectives, mean AUROC increased by 1.51 percentage points in MIMIC-IV and 1.23 percentage points in eICU following the second stage of training. The corresponding gains in mean AUPRC were 2.34 and 0.75 percentage points, respectively (Fig.~\ref{fig:figure7}c). These improvements highlight the value of combining self-supervised trajectory modeling with explicit clinical supervision to co-model the patient-state representations for diverse prediction tasks.

\section{Discussion}

Medical world models offer a way to represent evolving patient states by integrating clinical observations and interventions over time. Here, we introduce \modelname, an EHR world model that learns transferable patient-state representations from longitudinal clinical records. Through semantics-aware event tokenization, temporal causal fusion, and two-stage training, \modelname integrates heterogeneous clinical events into a shared representation that supports diverse clinical prediction tasks.

Across 150 clinical tasks from five data sources, \modelname achieves the highest AUROC on 110 tasks and matches or comes within 0.05 AUROC of the best-performing comparator on 141 tasks (Fig.~\ref{fig:teaser}c). The same frozen patient-state representations support predictions of clinical outcomes, subsequent measurements, and responses following medication administration. Its predictive capability also extends to three external care settings, including routine care at Stanford Medicine, pediatric liver transplantation at Renji Hospital, and oncology trials from Project Data Sphere. These findings demonstrate the potential of the learned patient-state representations to support diverse clinical prediction tasks across populations and care settings.

\noindent\textbf{Learning Longitudinal Patient States from Heterogeneous Clinical Events}

Longitudinal EHRs contain events that vary in their semantic content, numerical scale, and timing. Learning a unified representation of these events requires modeling both their temporal dependencies and their clinical and quantitative relationships. Previous approaches have explored complementary aspects of this problem. HealthFlux models changes in a latent health state between multimodal observations~\cite{wang2026healthflux}, while Clin-JEPA learns to forecast patient trajectories in latent space~\cite{ClinJEPA}. PORTER combines event descriptions with numerical values to support transfer across clinical vocabularies~\cite{porter}, and EHR-WM forecasts trajectories conditional on recorded clinical actions~\cite{EHR-WM}.

\modelname addresses the heterogeneity of clinical records through a shared semantics-aware event tokenizer that encodes item descriptions, values, units, and domains. This design preserves both semantic context and quantitative measurements, enabling the model to learn relationships across diverse clinical events (Fig.~\ref{fig:methods}a). A causal Transformer with continuous-time positional encoding then integrates these sequential events across irregular time intervals into a unified patient-state representation.

This representation is optimized through a two-stage training framework, encouraging the model to capture clinically meaningful states by effectively leveraging the supervisory signals naturally present in patient trajectories. In the first stage, next-event and interval prediction are complemented by future-value ranking and value--unit equivalence learning. These objectives capture quantitative relationships among measurements alongside the temporal structure of clinical records. In the second stage, multitask predictive learning aligns patient-state representations with diverse clinical outcomes and subsequent measurements. Ablation studies show that both the additional objectives beyond conventional next-event prediction and the multitask learning stage improve mean AUROC and AUPRC on MIMIC-IV and eICU (Fig.~\ref{fig:figure7}). These results highlight the value of combining temporal modeling with quantitative and clinical supervision.

\noindent\textbf{Clinical and Scientific Implications}

\noindent\textbf{Towards patient digital twins.}
A central goal of patient digital twins is to maintain an evolving representation of an individual's health and update predictions as new observations and interventions become available~\cite{Delphi,DTGPT,ICUGuardian,medDreamer}. In clinical practice, measurements are often separated by hours or days, during which patients may receive multiple treatments. Our results show that \modelname can predict subsequent laboratory abnormalities even when the next target measurement occurs more than 72~h after the prediction time (Fig.~\ref{fig:time-to-test}). Masking recorded treatment actions also reduces predictive performance for measurements after medication administration (Fig.~\ref{fig:medication-masking}), suggesting that \modelname incorporates information about treatment actions when forecasting subsequent patient states. These findings suggest that \modelname could provide a foundation for updating clinical forecasts throughout a patient's hospital stay.

\noindent\textbf{Transfer across patient populations and care settings.}
The results at Stanford Medicine demonstrate that patient-state representations learned from hospital records can transfer to routine care in another healthcare system (Fig.~\ref{fig:figure4}). Our findings at Renji Hospital further illustrate their potential in specialized pediatric care, where labeled data are often limited. Despite differences in patient age, underlying conditions, healthcare systems, and laboratory reference intervals, \modelname achieved the highest median AUROC of 0.813 across 19 postoperative laboratory markers in children following liver transplantation (Fig.~\ref{fig:renji-markers}). Together, these findings suggest that hospitals could adapt pretrained patient-state representations to local prediction needs using relatively simple task-specific classifiers, offering a more effective way to develop predictive models for specialized populations.

\noindent\textbf{Supporting clinical trials.}
Clinical trials typically follow predefined visit schedules, although the risk of serious adverse events varies across participants and over time. Across nine oncology trials, using trial-specific thresholds selected on the validation data, \modelname flagged 10.0\% of test visit intervals as high risk and anticipated 26.9\% of first recorded serious adverse events (Fig.~\ref{fig:trial-sae-capture}). These findings highlight the potential of \modelname to identify periods of elevated risk and support more targeted monitoring between scheduled visits. More broadly, faithfully capturing how patient states evolve over time could pave the way for virtual clinical trials by enabling the evaluation of alternative study designs through simulated patient trajectories~\cite{noori2026world}, though realizing this potential will require further development and validation.

\noindent\textbf{Limitations.} First, Both training stages relied on records from adult hospital and intensive care patients in two US databases. Although the learned representations transferred to several external cohorts, their applicability to primary care and broader outpatient populations remains uncertain. Second, although linear probing keeps the pretrained patient-state representations frozen, fitting task-specific classifiers still requires some labeled examples from the target center. When local labels are scarce or unavailable, in-context learning through natural language instructions or a few labeled examples could offer a more flexible approach to local adaptation, warranting further investigation. Finally, because all evaluations relied on retrospective records, our findings primarily serve as a proof-of-concept validation of the methodology. Establishing the model's efficacy in real-world clinical practice will require more rigorous prospective, multi-center clinical trials.

\section{Methods}

\subsection{Training Cohort Construction}\label{sec:training_cohorts}

In this section, we describe our training cohort, which was drawn from MIMIC-IV (v3.1)~\cite{MIMIC_IV} and the eICU Collaborative Research Database (v2.0; eICU)~\cite{eICU}. Within each database, we filtered raw records to select eligible hospitalizations and assigned patients to fixed training, validation, and test splits, ensuring that all encounters for a given patient were assigned to a single split and that no patient-level information leakage occurred across splits~(Extended Data Fig.~\ref{fig:ed-cohorts}a).

\noindent\textbf{MIMIC-IV.}
The MIMIC-IV database contained records for 364,627 patients. Patients without a hospital admission had only isolated outpatient tests or brief visits without hospital admission rather than continuous inpatient monitoring, treatment, and outcome records. By checking inpatient admission records, we excluded 141,187 patients with no hospital admission, retaining 223,440 inpatients across 546,012 unique hospitalizations. A stratified 8:1:1 patient-level split assigned 178,834 patients (436,827 admissions) to training, 22,204 (54,554 admissions) to validation, and 22,402 (54,631 admissions) to testing.

\noindent\textbf{eICU.}
The eICU database contained 139,367 patients and 200,859 ICU stays. To align cohort selection with prior work on ICU prediction~\cite{GenHPF}, and given that ages above 89 years are masked under privacy de-identification without exact numerical values, we matched patient demographics with hospitalization timelines and selected hospitalizations whose first ICU stay involved a patient aged 18--89 years with at least 24 hours of care. This step excluded 39,030 patients and retained 100,337 eligible patients. A fixed 70:15:15 patient-level split assigned 70,237 patients to training, 15,050 to validation, and 15,050 to testing.

\noindent \textbf{Data structuring.}  We extracted timestamped events from heterogeneous source CSV tables by linking records using patient and encounter identifiers. Each event $e_i=(m_i,v_i,u_i,c_i)$ encoded the clinical item description, numerical or textual value and unit where applicable, and OMOP domain, while event time $t_i$ denoted estimated patient age in days, forming a chronological sequence $S=\{(t_1,e_1),\dots ,(t_N,e_N)\}$. For MIMIC-IV, we joined admissions chronologically for each patient into one patient sequence, whereas for eICU, we merged ICU stays only within the same hospitalization into one sequence per hospitalization.

\subsection{Architecture of \modelname}\label{sec:architecture}

\begin{figure}[!t]
    \centering
    \includegraphics[width=\linewidth]{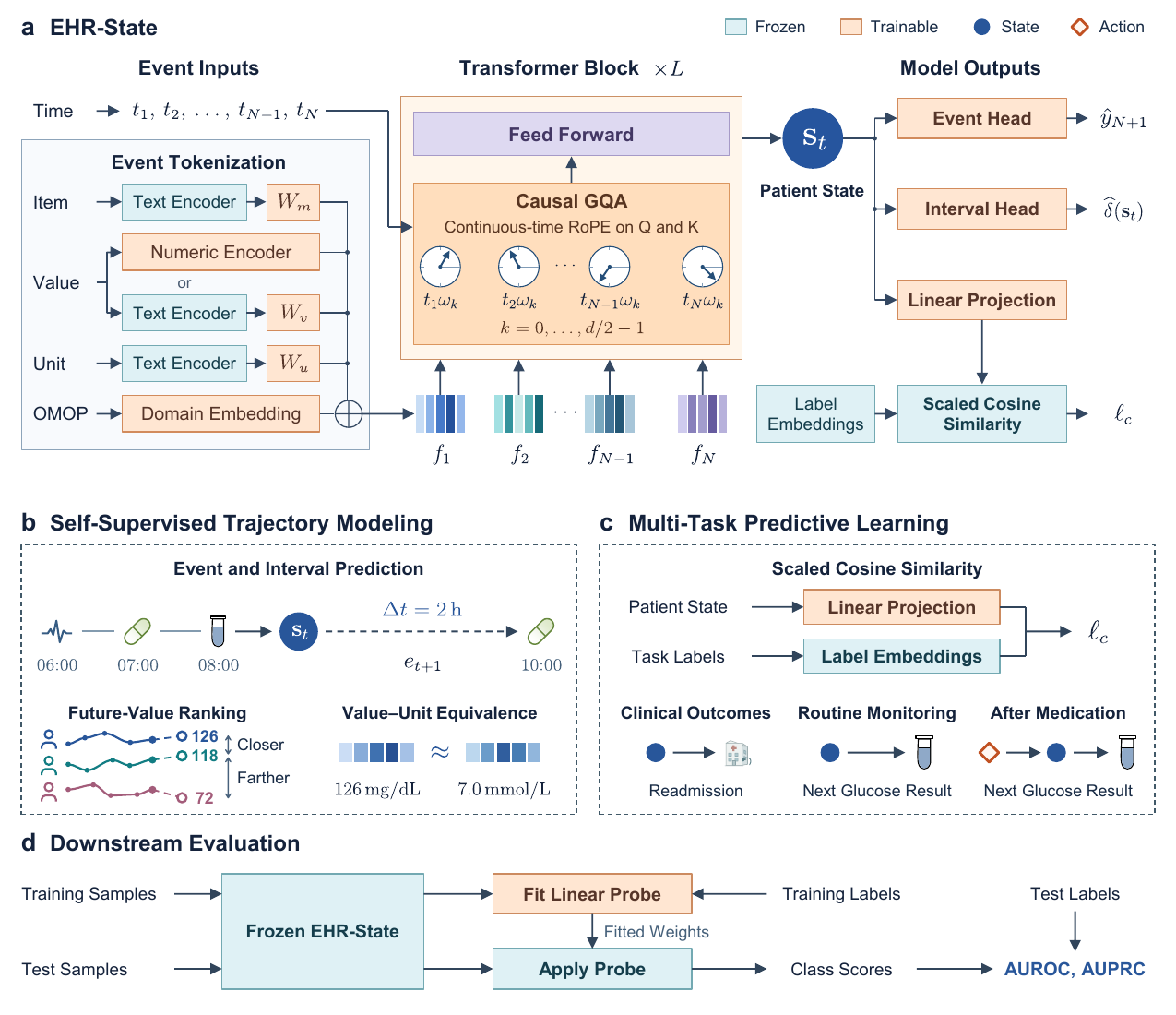}
    \caption{\textbf{Architecture, training and evaluation of \modelname.}
    \textbf{a}, Event tokenization and a causal Transformer backbone mapping longitudinal clinical events and timestamps into the patient state $\mathbf{s}_t$.
    \textbf{b}, Self-supervised trajectory modeling combining event and interval prediction, value--unit equivalence and future-value ranking.
    \textbf{c}, Multi-task predictive learning aligns patient-state representations with frozen label embeddings to predict clinical outcomes and subsequent measurements during routine monitoring and after medication administration.
    \textbf{d}, Downstream evaluation fitting task-specific linear probes to frozen \modelname representations.}
    \label{fig:methods}
\end{figure}

In this section, we introduce the main architecture of \modelname. Given a patient's clinical history observed up to prediction time $t$ as a chronologically ordered event sequence $\mathcal{S}=\{(t_1, e_1),\ldots,(t_N, e_N)\}$, with $t_1\le\cdots\le t_N\le t$, where each event is represented as $e_i=(m_i,\,v_i,\,u_i,\,c_i)$ and $t_N$ is the timestamp of the patient's most recent recorded event on or before $t$, \modelname $\Phi_\mathrm{state}$ encodes $\mathcal{S}_t$ into a high-dimensional implicit patient-state representation $\mathbf{s}_t$ through two main submodules: a semantics-aware event tokenizer and a temporal causal Transformer for event sequence fusion~(Fig.~\ref{fig:methods}a).

\noindent\textbf{Event tokenization.} Each clinical event $e_i$ is represented as a single input token $f_i$~(Fig.~\ref{fig:methods}a). To accommodate the heterogeneous information recorded in EHRs, we separately encode the clinical item description, value, unit and OMOP domain.

Specifically, we treat each item description $m_i$ as free text and encode it as $f^{\mathrm{item}}_i = W_m (\Phi_{\mathrm{text}}(m_i))$, where $\Phi_{\mathrm{text}}$ denotes a frozen biomedical text encoder (BioLORD-2023~\cite{BioLORD}) and $W_m$ is a trainable linear projection. For the value $v_i$ and its associated unit $u_i$, if values are textual, we use the same text encoder to encode them. Otherwise, for continuous numerical values, we adopt a numerical encoder based on periodic--linear--ReLU embeddings (PLR(lite))~\cite{NumericalFeatureEmbeddings,TabR}. We compute periodic features using a learnable frequency vector $\mathbf{w}_r$ associated with each item--unit pair $r=(m_i,u_i)$:
\begin{equation}
    \boldsymbol{\phi}_r(v_i)
    = \operatorname{concat}\!\left(
        \cos(2\pi v_i\mathbf{w}_r),\,
        \sin(2\pi v_i\mathbf{w}_r)
    \right).
\end{equation}
The value and unit embeddings are then given by
\begin{equation}
    f^{\mathrm{value}}_i =
    \begin{cases}
        W_v\Phi_{\mathrm{text}}(v_i), & \text{if } v_i \text{ is textual},\\
        \Phi_{\mathrm{num}}(\boldsymbol{\phi}_r(v_i)), &
        \text{if } v_i \text{ is numerical},
    \end{cases}
    \qquad
    f^{\mathrm{unit}}_i = W_u\Phi_{\mathrm{text}}(u_i),
\end{equation}
where $\Phi_{\mathrm{num}}$ is a trainable two-layer multilayer perceptron~(MLP) with ReLU activation, and $W_v$ and $W_u$ are linear projections.
Since the set of OMOP domains is predefined, we represent the domain $c_i$
using a learnable embedding table:
\begin{equation}
    f^{\mathrm{domain}}_i =
    \sum_{k=1}^{K} \mathbb{I}(c_i=k)\,\mathbf{e}^{\mathrm{domain}}_k,
\end{equation}
where $\mathbb{I}(\cdot)$ denotes the indicator function, $K$ is the number
of predefined OMOP domains, and $\mathbf{e}^{\mathrm{domain}}_k$ is the
learnable embedding of the $k$-th domain. We construct the event token $f_i$ by summing the four component embeddings:
\begin{equation}
    f_i =
    f^{\mathrm{item}}_i +
    f^{\mathrm{value}}_i +
    f^{\mathrm{unit}}_i +
    f^{\mathrm{domain}}_i.
\end{equation}

This embedding layer preserves the semantic information in raw textual descriptions and leverages the continuous structure of numerical values. Conventional EHR event embedding approaches~\cite{Delphi,Foresight,BEHRT,MedBERT,TransformerEHR,EHRSHOT} often map clinical events to discrete token IDs, each associated with a learnable embedding. These IDs do not explicitly encode semantic similarities or numerical relationships between events, requiring the model to recover these underlying relationships from training data. In contrast, our approach directly encodes the textual semantics of clinical items and the continuous structure of numerical values into the input embeddings. This allows semantically similar item descriptions and numerically close values of the same measurement to share statistical strength during training. It may also facilitate generalization to unseen items or values, as the model can directly leverage their semantic or numerical relationships with those observed during training.

\noindent\textbf{Temporal sequence fusion.} The event tokens $f_1,\ldots,f_N$ are arranged in chronological order and processed by a GPT-style Transformer~\cite{GPT2} with causal self-attention~(Fig.~\ref{fig:methods}a).

The main distinction lies in the positional encoding. Since clinical events occur at irregular intervals, we apply rotary positional encoding (RoPE)~\cite{RoPE} using the actual event timestamps $t_i$ rather than discrete sequence indices $i$. At each Transformer layer, the attention inner product between the query at event $i$ and the key at an earlier event $j$ satisfies
\begin{equation}
    \big(R(t_i)\mathbf{q}_i\big)^\top
    \big(R(t_j)\mathbf{k}_j\big)
    = \mathbf{q}_i^\top R(t_j-t_i)\mathbf{k}_j,
\end{equation}
where $\mathbf{q}_i$ and $\mathbf{k}_j$ are the query and key vectors, respectively, and $R(t)$ is the rotary transformation matrix that rotates each coordinate pair by an angle $t\omega_k$. The frequencies are defined as $\omega_k = 10000^{-2k/(d/2-1)}$ for $k=0,\ldots,d/2-1$, where $d$ is the attention head dimension. This formulation allows attention to explicitly capture the relative time difference between events. To represent the entire sequence, we take the final-layer output corresponding to the last valid event $(t_N,e_N)$:
\begin{equation}
    \mathbf{s}_t = \Phi_{\mathrm{state}}(S_t) = 
    \left[
        \Phi_{\mathrm{fusion}}\!\left(
            \{(t_1,f_1),\dots,(t_N,f_N)\}
        \right)
    \right]_N,
\end{equation}
where $\Phi_{\mathrm{fusion}}$ denotes the Transformer-based fusion module and $[\cdot]_N$ selects the output at the last valid event position. Supplementary Table~\ref{tab:model_architecture_details} provides the full architectural configuration and parameter counts.

\subsection{Two-Stage Patient State Learning}\label{sec:two_stage_training}

To optimize the patient-state representation $\mathbf{s}_t$, we train \modelname in two stages, namely, \textit{self-supervised trajectory modeling} and \textit{multi-task predictive learning}. The first stage captures temporal dynamics and the semantics of quantitative measurements from raw longitudinal event streams. The second stage aligns the resulting patient-state representation with multiple clinical prediction tasks, encouraging it to capture information relevant to clinical outcomes and subsequent measurements during routine monitoring and after medication administration.

\subsubsection{Self-Supervised Trajectory Modeling}\label{sec:stage1_trajectory}

In this stage, we jointly train \modelname with three self-supervised objectives (Fig.~\ref{fig:methods}b), namely, \textit{next event and interval prediction}, \textit{future-value ranking}, and \textit{value--unit equivalence}. The first two provide scalable supervision for modeling patient trajectory dynamics, while the third regularizes the event embedding layer.

\noindent\textbf{Next event and interval prediction.}
We first leverage the temporal ordering of clinical events to supervise the patient-state representation $\textbf{s}_t$ by predicting the identity and timing of the next event. At each event position $i$, let $\mathbf{s}_i=\Phi_{\mathrm{state}}(\{(t_j,e_j)\}_{j=1}^{i})$ denote the patient state immediately after observing event $e_i$. Given $\mathbf{s}_i$, a linear head followed by softmax predicts the distribution over the next event $y_{i+1}$, while a separate linear head predicts the log-transformed time interval until its occurrence. With $\Delta t_i=t_{i+1}-t_i$, we optimize the following two losses,
\begin{equation}
\begin{aligned}
    \mathcal{L}_{\mathrm{event},i}
    &=-\log p(y_{i+1}\mid\mathbf{s}_i), \\
    \mathcal{L}_{\mathrm{interval},i}
    &=\operatorname{SmoothL1}\!\left(
        \widehat{\delta}(\mathbf{s}_i),
        \log\!\left(1+\frac{\Delta t_i}{1\,\mathrm{min}}\right)
    \right).
\end{aligned}
\end{equation}
Following prior work on autoregressive next-event prediction~\cite{Foresight,EHRSHOT}, we formulate event prediction as a discrete classification task. Specifically, $y_{i+1}$ is a vocabulary token jointly defined by the clinical item, unit, and categorical or discretized numerical value of the next event.

\noindent\textbf{Future-value ranking.}
Since next-event prediction discretizes numerical values into categorical labels, it provides limited supervision on their relative magnitudes. We therefore introduce a ranking loss that encourages the model to predict the relative magnitudes of future values for a given measurement, thereby enriching the patient-state representation with fine-grained quantitative information.

Formally, given an input event sequence $\mathcal{S}$ ending at an anchor measurement at time $t$, we first identify the next recorded value of the same numerical item--unit pair $(m_{\mathrm{tar}},u_{\mathrm{tar}})$ within 48 hours after $t$.
We then append a query token at the end of the event token sequence $f_1,\ldots,f_N$.
The query token is defined as
\begin{equation}
f_{\mathrm{query}} =
f^{\mathrm{item}}_{\mathrm{tar}} +
f^{\mathrm{unit}}_{\mathrm{tar}} +
f_{\mathrm{mask}},
\end{equation}
where $f_{\mathrm{mask}}$ denotes a learnable placeholder embedding for the unspecified value and OMOP domain. The query token shares the timestamp $t$ of the anchor measurement.
The Transformer fusion block then integrates the query with the patient's observed events. The hidden state at the query position is linearly projected and $\ell_2$-normalized to obtain the query-conditioned patient state representation $\mathbf{s}^q_t$, which is intended to capture the patient's future dynamics with respect to the target measurement.
We optimize this representation using a ranking loss.

Specifically, we sample $K$ additional event sequences containing the target item--unit pair $(m_{\mathrm{tar}},u_{\mathrm{tar}})$ to form a comparison group with equal numbers of sequences from each of 8 predefined quantile strata. For each sampled sequence, we select an anchor time $t'$ within 48 hours before the next measurement of the target item--unit pair and obtain the corresponding query-conditioned state representation $\hat{\mathbf{s}}^q_{t'}$ in the same manner. The representation distance between the original sequence and a sampled sequence is
\begin{equation}
d^{\mathrm{rep}} =
\left\|\hat{\mathbf{s}}^q_{t'}-\mathbf{s}^q_t\right\|_2.
\end{equation}
We define the target distance based on the relative ranks of the observed measurement values across eligible training sequences. Since an event sequence may contain multiple eligible anchors associated with $(m_{\mathrm{tar}},u_{\mathrm{tar}})$, we first compute the median target value across all eligible anchors in each sequence. This median summarizes the patient's typical measurement level for the target item--unit pair across these anchors. We then rank the eligible training sequences by their median values and partition them into 8 ordered quantile strata. The stratum index serves as the ranking label for each sequence. Let $b$ and $\hat{b}$ denote the stratum indices of the original and sampled sequences, respectively. The target distance is defined as
\begin{equation}
d^{\mathrm{tar}}=|\hat{b}-b|.
\end{equation}
The target and representation distances are converted into target and predicted distributions, respectively, using the softmax function
\begin{equation}
P = \operatorname{softmax}_{k=1,\ldots,K}
\left(-\frac{d^{\mathrm{tar}}_k}{\tau_{\mathrm{tgt}}}\right), \quad
Q = \operatorname{softmax}_{k=1,\ldots,K}
\left(-\frac{d^{\mathrm{rep}}_k}{\tau_{\mathrm{pred}}}\right),
\end{equation}
where $\tau_{\mathrm{tgt}}$ and $\tau_{\mathrm{pred}}$ are temperature parameters. The ranking loss for each sequence is defined as the Kullback--Leibler (KL) divergence between the target and predicted distributions
\begin{equation}
\mathcal{L}_{\mathrm{ranking}}=D_{\mathrm{KL}}(P\|Q).
\end{equation}
This loss encourages patient representations belonging to the same or nearby quantile strata to have similar query-conditioned representations.

\vspace{3pt}
\noindent\textbf{Value--unit equivalence.} In addition to the first two losses, which optimize the fused patient-state representations, we introduce an equivalence loss on the value and unit embeddings of the event tokenizer to incorporate prior knowledge of numerical relationships. The key intuition is that the same physical quantity can be expressed by different value--unit pairs (e.g., $1\,\mathrm{g}$ and $1{,}000\,\mathrm{mg}$). We therefore encourage the event embeddings to preserve this equivalence across unit transformations.

Given an anchor unit $u_i$ from an event $e_i$, we first identify its unit family among the units observed in the training set, defined as
\begin{equation}
\mathbf{g}_i = \{u_j \in \mathcal{U}_{\mathrm{train}} \mid
u_j \text{ is mutually convertible with } u_i\},
\end{equation}
where $\mathcal{U}_{\mathrm{train}}$ denotes the set of units observed in the training set.
We then randomly select a compatible unit $u_1 \in \mathbf{g}_i$ and convert the observed value ranges for $u_i$ and $u_1$ to a common reference unit. We randomly sample a positive value from the intersection of the converted ranges and express it in $u_i$ and $u_1$, yielding two equivalent value--unit pairs, $(v_i,u_i)$ and $(v_1,u_1)$.

Using $(v_i,u_i)$ as the anchor, we construct a comparison group of $M = M_1 + M_2$ value--unit pairs. The group includes $(v_1,u_1)$ and $M_1-1$ additional pairs whose units belong to $\mathbf{g}_i$, together with $M_2$ pairs whose units fall outside $\mathbf{g}_i$. For each additional pair in the same unit family, we select a compatible unit and sample a positive value from the intersection of its observed range and that of $u_i$, after converting both ranges to a common reference unit. For each of the $M_2$ pairs outside the anchor's unit family, we randomly select a unit and sample a value from its observed range in the training set. The resulting comparison group is
\begin{equation}
\{(v_1,u_1),\ldots,(v_{j},u_{j}),\ldots,(v_M,u_M)\}.
\end{equation}
The reference distance between  $(v_i,u_i)$ and any comparison pair $(v_j,u_j)$ is computed as
\begin{equation}
    d_{ij} =
\begin{cases}
\left|\log q_i - \log q_j\right|, & \text{if } \mathbf{g}_i = \mathbf{g}_j,\\
\lambda, & \text{if } \mathbf{g}_i \neq \mathbf{g}_j,
\end{cases}
\end{equation}
where $q_i$ and $q_j$ denote the corresponding values after conversion to the fixed reference unit of their shared family. For pairs within the same unit family, the distance reflects the difference in their log-transformed values. For pairs from different unit families, we assign a constant penalty $\lambda$, a large positive hyperparameter.
The token embedding similarity between them is defined as
\begin{equation}
s_{ij} = \cos\!\left(
\Phi_{\mathrm{vu}}(f^{\mathrm{value}}_i, f^{\mathrm{unit}}_i),
\Phi_{\mathrm{vu}}(f^{\mathrm{value}}_j, f^{\mathrm{unit}}_j)
\right),
\end{equation}
where $f^{\mathrm{value}}$ and $f^{\mathrm{unit}}$ denote the value and unit token embeddings produced by \modelname, respectively, and $\Phi_{\mathrm{vu}}$ is a lightweight two-layer MLP that fuses the value and unit embeddings.

For each anchor pair $(v_i,u_i)$, we construct the target and predicted distributions over the $M$ comparison pairs
\begin{equation}
P_i = \operatorname{softmax}_{j=1,\ldots,M}
\left(-\frac{d_{ij}}{\tau'_{\mathrm{tgt}}}\right), \quad
Q_i = \operatorname{softmax}_{j=1,\ldots,M}
\left(\frac{s_{ij}}{\tau'_{\mathrm{pred}}}\right),
\end{equation}
where $\tau'_{\mathrm{tgt}}$ and $\tau'_{\mathrm{pred}}$ are temperature parameters set to the same values as those used for future-value ranking. The value--unit equivalence loss for the anchor pair is then defined as
\begin{equation}
\mathcal{L}_{\mathrm{equivalence}}
= D_{\mathrm{KL}}(P_i\|Q_i).
\end{equation}
This objective encourages the embeddings to reflect numerical relationships across units, assigning higher similarity to equivalent or numerically closer quantities within the same unit family and lower similarity to quantities from different unit families.

\vspace{3pt}
\noindent \textbf{Final Loss.} Lastly, for each training batch, the event and interval losses are averaged over valid event positions, the ranking loss over patient sequences, and the equivalence loss over independently sampled value--unit expressions. The final joint training objective is given by
\begin{equation}
\mathcal{L}_{\mathrm{traj}} =
\mathcal{L}_{\mathrm{event}}+\mathcal{L}_{\mathrm{interval}}
+0.05\,\mathcal{L}_{\mathrm{ranking}}+0.005\,\mathcal{L}_{\mathrm{equivalence}}.
\end{equation}

\subsubsection{Multi-Task Predictive Learning}\label{sec:stage2_alignment}

After self-supervised trajectory modeling, we further train \modelname to predict clinical outcomes and subsequent clinical measurements across two common care settings (Fig.~\ref{fig:methods}c).
During routine monitoring, the model predicts the next measurement from the patient's clinical history.
Following medication administration, it predicts the first subsequent measurement using the clinical history and the recorded medication event.

\noindent\textbf{Unifying clinical predictions as text retrieval.} To accommodate the diversity of clinical measurements and outcomes within a unified training framework, we draw inspiration from CLIP~\cite{CLIP} and iCLIP~\cite{iCLIP} and reformulate clinical prediction tasks as text retrieval problems.
Specifically, a shared linear projection $\Phi_{\mathrm{proj}}$ maps the patient state $\mathbf{s}_t$ into a query representation. For each prediction target, the model ranks candidate label descriptions by their similarity to this query. For example, the same query may rank ``The next glucose measurement is above the reference range'' and ``The next sodium measurement is within the reference range'' highest in their respective candidate sets, indicating predictions of elevated glucose and normal sodium levels, respectively. Thus, prediction tasks can all be formulated in this way by defining appropriate natural language descriptions for their corresponding labels.

Let $\mathcal{C}_k$ denote the set of candidate label descriptions for prediction target $k$. For example, for the glucose abnormality prediction task, $\mathcal{C}_k$ includes ``The next glucose measurement is above the reference range,'' ``The next glucose measurement is within the reference range,'' and ``The next glucose measurement is below the reference range.'' We encode each candidate description $c \in \mathcal{C}_k$ into a feature embedding $\mathbf{v}^{k}_{c}$ using a frozen biomedical language model (BioLORD-2023~\cite{BioLORD}).
Given a patient state representation $\mathbf{s}_t$, we compute the retrieval score for each candidate description as
\begin{equation}
\mathbf{z}_t = \operatorname{norm}\!\left(
\Phi_{\mathrm{proj}}(\mathbf{s}_t)\right), \quad 
\ell^{k}_{c} = \frac{\mathbf{z}_t^{\top}
\operatorname{norm}(\mathbf{v}^{k}_{c})}{\tau},
\end{equation}
where $\mathbf{z}_t$ is the normalized projection of the patient state, $\operatorname{norm}(\cdot)$ denotes $\ell_2$ normalization, and $\tau$ is a temperature parameter. Let $y_k$ denote the ground-truth label description for target $k$, corresponding to the candidate description that best matches the patient's observed outcome. In the glucose example above, $y_k$ denotes ``The next glucose measurement is above the reference range'' when the next glucose measurement in the patient's reference event records exceeds the upper bound of the reference range.
Since each patient may have multiple prediction targets, we use $T$ to denote the set of targets with available ground-truth labels for that input history. We adopt the InfoNCE loss to align the patient state representation with the corresponding label descriptions as
\begin{equation}
\mathcal{L}_{\mathrm{align}}
= -\frac{1}{|T|}\sum_{k\in T}
\log\frac{\exp(\ell^k_{y_k})}
{\sum_{c\in\mathcal{C}_k}\exp(\ell^k_c)}.
\end{equation}
Next, we describe how we construct training cases and derive ground-truth labels $y_k$ for the corresponding prediction targets from routinely recorded patient event sequences.

\paragraph{Predictive supervision mining.}\label{sec:predictive_supervision_mining}
We derived ground-truth labels for 18 binary clinical prediction tasks in MIMIC-IV following EHR-Bench~\cite{EHR_Bench} and seven in eICU. These tasks covered mortality, transfer, and readmission within specified time horizons, prolonged stays defined by length-of-stay thresholds, and discharge outcomes in eICU. In addition, MIMIC-IV provided 154 measurement targets, comprising 141 hospital laboratory tests and 13 ICU measurements. For each measurement target, we derived a binary or three-class label by comparing the observed value with its reported reference interval.

We constructed measurement prediction tasks under two settings. For routine monitoring, we selected the first measurement of each target after the observation time within the same hospital admission. For post-medication prediction, we linked each measurement to the most recent eligible medication administration and selected the first subsequent measurement of each target for that administration. For example, the model predicted whether the next blood glucose measurement after insulin administration or the next potassium measurement after furosemide administration would fall below, within, or above the reported reference interval. Supplementary Data~1\textsuperscript{\ref{fn:suppdata1}} summarizes the outcome definitions, clinical relevance, and representative preceding medications for the 83 measurement targets selected for evaluation.

We then paired each label with a patient input history consisting of up to 8,192 recent eligible events. For clinical outcome prediction, we defined the observation period according to the task. We used events from the ED stay for ED tasks, the first 24 hours of hospital or ICU admission for risk prediction, the 24 hours preceding discharge for 30- and 60-day readmission prediction, and the first 12 hours of the eICU stay for eICU tasks. For routine monitoring, we used 6-hour windows and ended each input history at the last measurement timestamp without concurrent drug exposure in the window. For post-medication prediction, we included the recorded medication administration as the final event in the input history.

For measurement prediction in either setting, we grouped targets that shared the same input history $i$ into a single training sample, with $T_i$ denoting the set of targets with available labels. Each clinical outcome sample contained a single prediction target. Overall, 178,829 MIMIC-IV and 69,940 eICU training patients contributed 9,956,884 and 697,491 samples, respectively, yielding a total of 10,654,375 training samples and 150,128,357 target labels.

\subsubsection{Implementation Details}

\paragraph{Architecture details}
We used a 24-layer causal Transformer~\cite{Transformer} with grouped-query attention comprising 32 query heads and 16 key/value heads, each of dimension 64. Each layer incorporated a SwiGLU feed-forward network~\cite{SwiGLU} and applied RMS normalization~\cite{RMSNorm} before the attention and feed-forward sublayers. Supplementary Table~\ref{tab:model_architecture_details} provides the full architectural configuration and parameter counts.

\paragraph{Shared training settings}
We implemented both training stages in PyTorch and used DeepSpeed ZeRO-2 for distributed training with BF16 precision (random seed 42). We used AdamW with weight decay of 0.01, a gradient clipping threshold of 1.0, and a three-phase learning rate schedule comprising linear warmup over the first 2\% of optimizer updates, a constant peak learning rate through 80\% of updates, and linear decay over the final 20\% to 10\% of each parameter group's peak rate. To reduce padding, we packed variable-length patient histories together, restricting causal attention to events within each original history.

\paragraph{Training details for self-supervised trajectory modeling}
Self-supervised trajectory modeling ran for 2,285 optimizer updates over five epochs in 13.45 hours on 32 NVIDIA A100 GPUs. The learning rate warmed up linearly over 46 updates to $10^{-4}$, remained constant through update 1,828, and decayed linearly to $10^{-5}$. Each next-event window contained up to 24,576 input events, packed to at most 24,576 events per GPU microbatch. Across all GPUs, each update also included 16 future-value ranking groups, and 167 scheduled updates processed 128 value--unit equivalence sets per update to traverse the equivalence pool once. Each ranking group comprised 4 distinct sequences sampled from each of 8 quantile strata for one item--unit pair ($B=32$). Each equivalence set contained 4 quantities from one unit family, each expressed in two equivalent forms, and shuffled sets were partitioned into comparison groups of up to 8 sets per loss ($M=64$ for a full group). The relative proportions of same-family positives and cross-family negatives were determined by the random grouping of equivalence sets. We used the final checkpoint (update 2,285) to initialize multi-task predictive learning.

\paragraph{Training details for multi-task predictive learning}
Multi-task predictive learning ran for a single epoch of 25,549 optimizer updates in 13.4 hours on 64 NVIDIA A100 GPUs, with linear warmup over 511 updates, a constant plateau until approximately update 20,440, and linear decay thereafter. Each history contained up to 8,192 events, and each packed microbatch contained up to 24,576 events and 256 histories per GPU. The temperature $\tau$ for text retrieval was fixed at 0.07.  Peak learning rates were $5\times10^{-6}$ for encoder weights, input embeddings, and the shared linear projection, and $2.5\times10^{-6}$ for normalization parameters and biases. Every 1,000 updates, we evaluated the model on a fixed validation subset of up to 128 records per task, with the sampling cap applied separately to predictions during routine monitoring and after medication administration. Based on validation performance, the checkpoint at update 25,000 was selected for all downstream evaluations.

Supplementary Tables~\ref{tab:training_configuration} and~\ref{tab:objective_configuration} list the training and objective-specific settings.

\subsection{Benchmark Construction}\label{sec:benchmark_curation}\label{sec:public_evaluation_benchmarks}
To evaluate our model, we constructed in-domain benchmarks from MIMIC-IV and eICU and out-of-domain benchmarks from EHRSHOT, our in-house pediatric liver transplantation cohort at Renji Hospital, and Project Data Sphere oncology clinical trials, comprising 150 clinical prediction tasks across six functional categories (Fig.~\ref{fig:figure2}a). For all downstream tasks, we performed linear probing by freezing \modelname and training a separate regularized linear classifier for each task on the patient-state representations $\mathbf{s}_t$ using the corresponding benchmark training split (Fig.~\ref{fig:methods}d). Each classifier was then evaluated on held-out test patients.

Specifically, longitudinal clinical status tasks (99 tasks, such as upcoming platelet count, albumin, or electrolyte status) assess whether a model can anticipate physiological deterioration early enough to guide repeat testing or regimen adjustments. Drug concentration and activity tasks (8 tasks, such as vancomycin, digoxin, and postoperative tacrolimus levels) support therapeutic drug monitoring for narrow-therapeutic-index agents to balance efficacy against toxicity or graft rejection. Mortality and acute-deterioration tasks (12 tasks, including in-hospital mortality and 12-hour ICU transfer) and hospital operational endpoints (16 tasks, including prolonged stay and 30- or 60-day readmission) inform timely escalation of inpatient care, bed allocation, and discharge planning. Finally, post-discharge disease-onset tasks (6 tasks, such as 1-year incident acute myocardial infarction or pancreatic cancer) and clinical-trial serious adverse event (SAE) tasks (9 trials) support targeted outpatient screening after discharge and risk-prioritized safety surveillance during scheduled trial follow-up. Supplementary Table~\ref{tab:cohort_partitions} summarizes the patient-level splits, Supplementary Table~\ref{tab:task_taxonomy_summary} details the task categories, prediction windows, and representative examples, and Extended Data Fig.~\ref{fig:ed-cohorts}b illustrates the sample construction workflows.

\subsubsection{In-domain benchmarks}
We used MIMIC-IV and eICU for in-domain evaluation, as their training splits were used to learn the patient-state representations (Section~\ref{sec:training_cohorts}). We reused these splits here, and all metrics were computed on held-out test patients excluded from both \modelname training and linear probing.

Although some evaluation tasks here were included in the \textit{multi-task predictive learning} stage, we trained a new linear classifier for each task on its corresponding training split. Each classifier was thus optimized specifically for a single prediction task, ensuring a consistent evaluation protocol and fair comparison with other baselines.

\textbf{MIMIC-IV.}
In addition to the inpatient admissions described in Section~\ref{sec:training_cohorts}, evaluating the emergency department (ED) tasks among the 18 EHR-Bench~\cite{EHR_Bench} clinical outcomes required including patients whose visits occurred exclusively in the ED without a subsequent hospital admission. We incorporated 79,369 such ED-only patients (excluded from `Two-Stage Patient State Learning') and partitioned them in the same 8:1:1 ratio while keeping all inpatient split assignments unchanged, yielding 302,809 evaluation patients in total (242,312 training, 30,209 validation, and 30,288 test; Supplementary Table~\ref{tab:cohort_partitions}) and 492,959 non-empty test records across the 18 outcome tasks, of which 270,794 were used to evaluate all nine models. For predictions during routine monitoring and after medication administration (Section~\ref{sec:predictive_supervision_mining}), we selected 83 of the 154 training targets for evaluation based on clinical relevance and suitability for prediction. Of these, 60 had three categories (low, normal, and high) and 23 had two (normal and high).
This yielded 83 tasks during routine monitoring (8,991,518 test labels) and the same 83 tasks after medication administration (3,936,709 test labels), bringing the total to 101 MIMIC-IV tasks.

\textbf{eICU.}
We evaluated all seven ICU clinical outcome tasks defined in Section~\ref{sec:predictive_supervision_mining} on the held-out test split of 15,050 patients (Section~\ref{sec:training_cohorts}), yielding 17,442 prediction records per task (Supplementary Table~\ref{tab:eicu_tasks}).

\subsubsection{Out-of-domain benchmarks}

\textbf{EHRSHOT.}
EHRSHOT~\cite{EHRSHOT} provided records from 6,238 patients at Stanford Medicine. We used its official patient partition, with 2,140 patients in training, 2,046 in validation, and 2,052 in testing. We evaluated 14 of its 15 tasks, excluding chest X-ray finding prediction because \modelname uses structured EHR events. To assess generalization to a different health system, we tested whether \modelname could predict hospital operational outcomes (two tasks) and ICU transfer (one task), anticipate abnormalities in upcoming laboratory tests (five tasks), and identify patients at risk of a new diagnosis within one year after discharge (six tasks).

We used the prediction timestamps and target labels supplied by the benchmark. Input histories contained structured, non-demographic events recorded on or before each prediction timestamp within the permitted history window. Supplementary Table~\ref{tab:ehrshot_tasks} lists the tasks and test record counts.

\textbf{Renji pediatric liver transplantation cohort.}\label{sec:renji_evaluation_cohort}
Our in-house cohort comprised 4,042 pediatric liver transplant recipients at Renji Hospital in Shanghai, China, with transplant dates ranging from October 21, 2006, to October 21, 2025. Recipients were assigned to training, validation, and test sets in a target ratio of 70:10:20, yielding 2,826, 407, and 809 recipients, respectively. All records from a recipient remained in the same partition. Clinical records were collected from the longitudinal follow-up database of Renji Hospital, including baseline characteristics, longitudinal laboratory tests, longitudinal medication records, and clinical events. Postoperative follow-up was conducted by dedicated follow-up nurses, with the frequency varying from weekly to annually depending on the time since discharge. Additional visits were scheduled promptly in the event of clinical fluctuations.

To assess whether \modelname could support postoperative monitoring in pediatric liver transplant recipients, we evaluated its ability to predict abnormalities in 19 key laboratory markers spanning liver and biliary function, coagulation, hematology, renal and metabolic status, and therapeutic drug monitoring. For each target, the input comprised the clinical history available before the test date, and the task was to predict whether the next observed result during postoperative days 0--365 would fall outside the reference interval applicable to the child's age and sex. We excluded samples with empty histories and records with conflicting status labels for the same recipient, day, and marker. The final test set contained 466,970 labels across the 19 targets. Supplementary Table~\ref{tab:renji_tasks} lists the markers and their individual test record counts.

\textbf{Oncology clinical trials.}
We assembled an evaluation cohort of 11,004 control-arm participants from nine oncology trials in Project Data Sphere~\cite{PDS}. The trials covered prostate, breast, colorectal, lung, ovarian, pancreatic, and unspecified adult solid tumors. Across trials, 8,803 participants were assigned to training, 1,104 to validation, and 1,097 to testing. Supplementary Table~\ref{tab:data_resources_of_PDSBench} provides the trial registrations, cancer types, and participant counts.

We constructed samples from consecutive observed visits and evaluated the common serious adverse event (SAE) endpoint separately in each trial to assess whether representations learned from routine care could support safety monitoring for SAE risk between visits under protocol-driven follow-up.
The input contained the clinical history available through the current visit. The label indicated whether at least one recorded SAE began after that visit and by the next observed visit, using the recorded onset date and the trial-specific definition of seriousness. In the test split, the initial 13,754 candidate visit intervals yielded 12,780 evaluable intervals after excluding one with an empty history and 973 with indeterminate labels. The retained intervals included 258 positive SAE labels.

\subsection{Baseline Methods}\label{sec:baseline_methods}

We benchmarked \modelname against eight representative comparators spanning four methodological families in structured EHR modeling: standard tabular predictors (LightGBM and logistic regression), irregular clinical time-series recurrent networks (LSTM and GRU-D), a portable language-grounded EHR foundation model (PORTER), and recent patient world models (Clin-JEPA, SMB-Structure, and EHR-WM). Count-based and recurrent models were trained end-to-end per task with validation-based selection, whereas pretrained foundation and world models were evaluated under the same linear-probing protocol as \modelname.

\begin{itemize}[itemsep=6pt,parsep=3pt]
    \item \textbf{LightGBM~\cite{lightgbm}.}
    Gradient-boosted decision trees remain one of the strongest supervised baselines on tabular clinical benchmarks, often rivaling or outperforming deep sequence models on aggregated EHR code-count features~\cite{EHRSHOT,EHR_Bench}. We trained task-specific LightGBM models on clinical code counts and patient age, following EHRSHOT's count-based approach.

    \item \textbf{Logistic regression.}
    Regularized logistic regression is a standard interpretable baseline in clinical risk modeling and foundation-model benchmarking~\cite{EHRSHOT}, establishing linear predictive performance on engineered count features. We fitted $\ell_2$-regularized logistic regression to the same features and selected the regularization strength by validation AUROC.

    \item \textbf{LSTM~\cite{LSTM}.}
    Long short-term memory networks are a classic gated recurrent architecture widely used in sequential ICU and inpatient risk prediction. A single-layer, 64-unit LSTM processed training-median-imputed hourly measurements with observation masks, followed by a linear classifier on the final hidden state and static features.

    \item \textbf{GRU-D~\cite{GRUD}.}
    GRU-D is a canonical clinical time-series recurrent network specifically designed for irregularly sampled EHR measurements with informative missingness, notable for introducing learnable exponential decays toward empirical means and decaying hidden states across observation gaps. A 64-unit GRU-D used the same hourly inputs, masks, and linear head as LSTM, adding learned decays for missing values and hidden states.

    \item \textbf{PORTER~\cite{porter}.}
    PORTER is a recent portable structured EHR foundation model notable for replacing hospital-specific medical codes with natural-language event descriptions while processing numerical measurements through a dedicated input pathway in an autoregressive Transformer. We pretrained PORTER on our training cohorts for this study and followed its frozen-backbone feature extraction approach, taking as the patient representation the hidden state of the last eligible event at or before the prediction cutoff.

    \item \textbf{Clin-JEPA~\cite{ClinJEPA}.}
    Clin-JEPA adapts the joint-embedding predictive architecture (JEPA) paradigm to longitudinal EHRs, notable for forecasting future patient trajectories directly in latent representation space rather than reconstructing discrete surface tokens. We trained its Qwen3-8B encoder and latent-state predictor on MIMIC-IV v3.1 using the authors' implementation and used the hidden state of the final non-padding token of each serialized history from the frozen Qwen3-8B encoder as the patient representation.

    \item \textbf{SMB-Structure~\cite{SMB}.}
    SMB-Structure is an LLM-backed longitudinal EHR world model notable for reframing serialized structured clinical histories through multi-objective state-transition pretraining rather than standard document modeling. Using the frozen SMB-v1 Qwen3-8B Multi-Objective encoder on chronologically serialized eligible histories, we took the hidden state at the final non-padding token of the last 3,300 tokens as the patient representation.

    \item \textbf{EHR-WM~\cite{EHR-WM}.}
    EHR-WM is an action-conditioned clinical world model notable for explicitly conditioning latent patient-state transitions on binned medication actions alongside physiological measurements. We pretrained the authors' action-conditioned world model once on fixed MIMIC-IV and eICU training splits using 6-hour measurement and medication-action bins, and took the encoded latent state of the last observed time bin available at the prediction cutoff from the frozen, validation-selected encoder as the patient representation.
\end{itemize}

\section*{Ethics approval and consent}
The retrospective pediatric liver transplantation study at Renji Hospital was approved by the Institutional Review Board of Renji Hospital under approval number \texttt{LY2026-416-C}. The requirement for informed consent was waived because of the retrospective study design.

\section*{Data availability}
MIMIC-IV v3.1 is available at \url{https://physionet.org/content/mimiciv/3.1/}, and the eICU Collaborative Research Database v2.0 is available at \url{https://physionet.org/content/eicu-crd/2.0/}. Both datasets require credentialed access through PhysioNet. EHRSHOT is available under a research data use agreement at \url{https://som-shahlab.github.io/ehrshot-website/docs/intro/dataset/}. The clinical trial datasets are available through Project Data Sphere at \url{https://data.projectdatasphere.org/projectdatasphere/html/home}. Ethics restrictions prevent public sharing of the pediatric liver transplantation cohort from Renji Hospital.

\section*{Code availability}
Source code is available at \url{https://github.com/MAGIC-AI4Med/EHR-State} under a \textit{CC BY-SA} license.

\section*{Author Contributions}

All authors meet the ICMJE authorship criteria. Z.W., P.Q. and J.Y. contributed equally to this work. Y.W. and C.W. are the corresponding authors.
Z.W., J.Y., P.Q., Y.W., Y.Z., W.X., T.Y., and C.W. conceived the study. Z.W., J.Y., P.Q., and C.W. designed the methodology. Z.W. and J.Y. curated the benchmark datasets and the pediatric liver transplantation cohort. Z.W. and P.Q. developed the software, conducted the experiments, analyzed and validated the results, and prepared the figures. H.S., T.Y., and C.W. provided research resources. Y.W., Y.Z., W.X., H.S., T.Y., and C.W. supervised the study. Z.W. and C.W. coordinated the project, and T.Y. and C.W. secured funding. Z.W. drafted the manuscript, and Z.W., P.Q., and C.W. reviewed and revised it.

All authors approved the final manuscript and agree to be accountable for all aspects of the work, including ensuring that questions about its accuracy or integrity are appropriately investigated and resolved.

\section*{Acknowledgements}
This work is supported by the Scientific Research Innovation Capability Support Project for Young Faculty (ZYGXQNJSKYCXNLZCXM-I22), the National Natural Science Foundation of China (No. 24Z031503678), and the  Shanghai Municipal Special Program for Basic Research on General AI Foundation Models (Grant No. 2025SHZDZX026D12). 

\section*{Competing interests}
The authors declare no competing interests.

\clearpage
\bibliographystyle{unsrt}
\bibliography{references} 

@article{jensen2012mining,
  title={Mining electronic health records: towards better research applications and clinical care},
  author={Jensen, Peter B and Jensen, Lars J and Brunak, S{\o}ren},
  journal={Nature Reviews Genetics},
  volume={13},
  number={6},
  pages={395--405},
  year={2012},
  publisher={Nature Publishing Group UK London}
}

@article{heumos2024open,
  title={An open-source framework for end-to-end analysis of electronic health record data},
  author={Heumos, Lukas and Ehmele, Philipp and Treis, Tim and Upmeier zu Belzen, Julius and Roellin, Eljas and May, Lilly and Namsaraeva, Altana and Horlava, Nastassya and Shitov, Vladimir A and Zhang, Xinyue and others},
  journal={Nature medicine},
  volume={30},
  number={11},
  pages={3369--3380},
  year={2024},
  publisher={Nature Publishing Group US New York}
}

@article{wornow2023shaky,
  title={The shaky foundations of large language models and foundation models for electronic health records},
  author={Wornow, Michael and Xu, Yizhe and Thapa, Rahul and Patel, Birju and Steinberg, Ethan and Fleming, Scott and Pfeffer, Michael A and Fries, Jason and Shah, Nigam H},
  journal={npj digital medicine},
  volume={6},
  number={1},
  pages={135},
  year={2023},
  publisher={Nature Publishing Group UK London}
}

@article{TransformerEHR,
  title={TransformEHR: transformer-based encoder-decoder generative model to enhance prediction of disease outcomes using electronic health records},
  author={Yang, Zhichao and Mitra, Avijit and Liu, Weisong and Berlowitz, Dan and Yu, Hong},
  journal={Nature communications},
  volume={14},
  number={1},
  pages={7857},
  year={2023},
  publisher={Nature Publishing Group UK London}
}

@inproceedings{MOTOR,
  title={MOTOR: A time-to-event foundation model for structured medical records},
  author={Steinberg, Ethan and Fries, Jason and Xu, Yizhe and Shah, Nigam},
  booktitle={International Conference on Learning Representations},
  volume={2024},
  pages={41038--41077},
  year={2024}
}

@article{MedBERT,
  title={Med-BERT: pretrained contextualized embeddings on large-scale structured electronic health records for disease prediction},
  author={Rasmy, Laila and Xiang, Yang and Xie, Ziqian and Tao, Cui and Zhi, Degui},
  journal={NPJ digital medicine},
  volume={4},
  number={1},
  pages={86},
  year={2021},
  publisher={Nature Publishing Group UK London}
}

@article{BEHRT,
  title={BEHRT: transformer for electronic health records},
  author={Li, Yikuan and Rao, Shishir and Solares, Jos{\'e} Roberto Ayala and Hassaine, Abdelaali and Ramakrishnan, Rema and Canoy, Dexter and Zhu, Yajie and Rahimi, Kazem and Salimi-Khorshidi, Gholamreza},
  journal={Scientific reports},
  volume={10},
  number={1},
  pages={7155},
  year={2020},
  publisher={Nature Publishing Group UK London}
}

@article{Foresight,
  title={Foresight—a generative pretrained transformer for modelling of patient timelines using electronic health records: a retrospective modelling study},
  author={Kraljevic, Zeljko and Bean, Dan and Shek, Anthony and Bendayan, Rebecca and Hemingway, Harry and Yeung, Joshua Au and Deng, Alexander and Balston, Alfred and Ross, Jack and Idowu, Esther and others},
  journal={The Lancet Digital Health},
  volume={6},
  number={4},
  pages={e281--e290},
  year={2024},
  publisher={Elsevier}
}

@article{kirchler2026large,
  title={Large language models improve transferability of electronic health record-based predictions across countries and coding systems},
  author={Kirchler, Matthias and Ferro, Matteo and Lorenzini, Veronica and van de Water, Robin P and FinnGen Ganna Andrea 3 and Lippert, Christoph and Ganna, Andrea},
  journal={npj Digital Medicine},
  volume={9},
  number={1},
  pages={177},
  year={2026},
  publisher={Nature Publishing Group UK, London}
}

@article{OMOP,
  title={Observational Health Data Sciences and Informatics (OHDSI): opportunities for observational researchers},
  author={Hripcsak, George and Duke, Jon D and Shah, Nigam H and Reich, Christian G and Huser, Vojtech and Schuemie, Martijn J and Suchard, Marc A and Park, Rae Woong and Wong, Ian Chi Kei and Rijnbeek, Peter R and others},
  journal={Studies in health technology and informatics},
  volume={216},
  pages={574},
  year={2015}
}

@article{Transformer,
  title={Attention is all you need},
  author={Vaswani, Ashish and Shazeer, Noam and Parmar, Niki and Uszkoreit, Jakob and Jones, Llion and Gomez, Aidan N and Kaiser, {\L}ukasz and Polosukhin, Illia},
  journal={Advances in neural information processing systems},
  volume={30},
  year={2017}
}

@article{EHR_Bench,
  title={EHR-R1: A Reasoning-Enhanced Foundational Language Model for Electronic Health Record Analysis},
  author={Liao, Yusheng and Wu, Chaoyi and Liu, Junwei and Jiang, Shuyang and Qiu, Pengcheng and Wang, Haowen and Yue, Yun and Zhen, Shuai and Wang, Jian and Fan, Qianrui and others},
  journal={arXiv preprint arXiv:2510.25628},
  year={2025}
}

@article{MIMIC_IV,
  title={MIMIC-IV, a freely accessible electronic health record dataset},
  author={Johnson, Alistair EW and Bulgarelli, Lucas and Shen, Lu and Gayles, Alvin and Shammout, Ayad and Horng, Steven and Pollard, Tom J and Hao, Sicheng and Moody, Benjamin and Gow, Brian and others},
  journal={Scientific data},
  volume={10},
  number={1},
  pages={1},
  year={2023},
  publisher={Nature Publishing Group UK London}
}

@inproceedings{EHRSHOT,
 author = {Wornow, Michael and Thapa, Rahul and Steinberg, Ethan and Fries, Jason and Shah, Nigam},
 booktitle = {Advances in Neural Information Processing Systems},
 editor = {A. Oh and T. Naumann and A. Globerson and K. Saenko and M. Hardt and S. Levine},
 pages = {67125--67137},
 publisher = {Curran Associates, Inc.},
 title = {EHRSHOT: An EHR Benchmark for Few-Shot Evaluation of Foundation Models},
 url = {https://proceedings.neurips.cc/paper_files/paper/2023/file/d42db1f74df54cb992b3956eb7f15a6f-Paper-Datasets_and_Benchmarks.pdf},
 volume = {36},
 year = {2023}
}

@article{GenHPF,
  title={Genhpf: General healthcare predictive framework for multi-task multi-source learning},
  author={Hur, Kyunghoon and Oh, Jungwoo and Kim, Junu and Kim, Jiyoun and Lee, Min Jae and Cho, Eunbyeol and Moon, Seong-Eun and Kim, Young-Hak and Atallah, Louis and Choi, Edward},
  journal={IEEE Journal of Biomedical and Health Informatics},
  volume={28},
  number={1},
  pages={502--513},
  year={2023},
  publisher={IEEE}
}

@article{eICU,
  title={The eICU Collaborative Research Database, a freely available multi-center database for critical care research},
  author={Pollard, Tom J and Johnson, Alistair EW and Raffa, Jesse D and Celi, Leo A and Mark, Roger G and Badawi, Omar},
  journal={Scientific data},
  volume={5},
  number={1},
  pages={180178},
  year={2018},
  publisher={Nature Publishing Group}
}

@article{Delphi,
  title={Learning the natural history of human disease with generative transformers},
  author={Shmatko, Artem and Jung, Alexander Wolfgang and Gaurav, Kumar and Brunak, S{\o}ren and Mortensen, Laust Hvas and Birney, Ewan and Fitzgerald, Tom and Gerstung, Moritz},
  journal={Nature},
  volume={647},
  number={8088},
  pages={248--256},
  year={2025},
  publisher={Nature Publishing Group UK London}
}

@inproceedings{NumericalFeatureEmbeddings,
  title     = {On Embeddings for Numerical Features in Tabular Deep Learning},
  author    = {Gorishniy, Yury and Rubachev, Ivan and Babenko, Artem},
  booktitle = {Advances in Neural Information Processing Systems},
  volume    = {35},
  pages     = {24991--25004},
  year      = {2022}
}

@inproceedings{TabR,
  title     = {{TabR}: Tabular Deep Learning Meets Nearest Neighbors},
  author    = {Gorishniy, Yury and Rubachev, Ivan and Kartashev, Nikolay and Shlenskii, Daniil and Kotelnikov, Akim and Babenko, Artem},
  booktitle = {The Twelfth International Conference on Learning Representations},
  year      = {2024}
}

@article{guo2026tokenization,
  title={Tokenization tradeoffs in structured EHR foundation models},
  author={Guo, Lin Lawrence and Arciniegas, Santiago Eduardo and Lee, Joseph Jihyung and Yan, Adam Paul and Tomlinson, George and Fries, Jason and Sung, Lillian},
  journal={arXiv preprint arXiv:2603.15644},
  year={2026}
}

@article{mccann2026continuous,
  title={Continuous value tokenization improves medical event foundation models},
  author={McCann, Kent A and Shin, Ikgyu and Li, Huan and White, Davis and Melnick, Edward R and Iscoe, Mark S and Loza, Andrew J},
  journal={medRxiv},
  pages={2026--08},
  year={2026},
  publisher={Cold Spring Harbor Laboratory Press}
}

@article{porter,
  title={PORTER: Language-Grounded Event Representations for Portable Structured EHR Foundation Models},
  author={Guo, Lin Lawrence and Yan, Adam Paul and Vettese, Emily and Sung, Lillian},
  journal={arXiv preprint arXiv:2606.24102},
  year={2026}
}

@inproceedings{lightgbm,
  title={Lightgbm: A highly efficient gradient boosting decision tree},
  author={Ke, Guolin and Meng, Qi and Finley, Thomas and Wang, Taifeng and Chen, Wei and Ma, Weidong and Ye, Qiwei and Liu, Tie-Yan},
  booktitle={Advances in Neural Information Processing Systems},
  volume={30},
  year={2017}
}

@article{PDS,
    author = {Green, Angela K. and Reeder-Hayes, Katherine E. and Corty, Robert W. and Basch, Ethan and Milowsky, Mathew I. and Dusetzina, Stacie B. and Bennett, Antonia V. and Wood, William A.},
    title = {The Project Data Sphere Initiative: Accelerating Cancer Research by Sharing Data},
    journal = {The Oncologist},
    volume = {20},
    number = {5},
    pages = {464-e20},
    year = {2015},
    month = {05},
    issn = {1083-7159},
    doi = {10.1634/theoncologist.2014-0431},
    url = {https://doi.org/10.1634/theoncologist.2014-0431},
    eprint = {https://academic.oup.com/oncolo/article-pdf/20/5/464/41870066/oncolo_20_5_464.pdf},
}

@article{RoPE,
title = {RoFormer: Enhanced transformer with Rotary Position Embedding},
journal = {Neurocomputing},
volume = {568},
pages = {127063},
year = {2024},
issn = {0925-2312},
doi = {https://doi.org/10.1016/j.neucom.2023.127063},
url = {https://www.sciencedirect.com/science/article/pii/S0925231223011864},
author = {Jianlin Su and Murtadha Ahmed and Yu Lu and Shengfeng Pan and Wen Bo and Yunfeng Liu}
}

@misc{DiagGym,
  author = {Qiu, Pengcheng and Wu, Chaoyi and Liu, Junwei and Zheng, Qiaoyu and Liao, Yusheng and Wang, Haowen and Yue, Yun and Fan, Qianrui and Zhen, Shuai and Wang, Jian and Gu, Jinjie and Wang, Yanfeng and Zhang, Ya and Xie, Weidi},
  title = {Evolving Interactive Diagnostic Agents in a Virtual Clinical Environment},
  year = {2026},
  eprint = {2510.24654},
  archivePrefix = {arXiv},
  primaryClass = {cs.CL},
  doi = {10.48550/arXiv.2510.24654},
  url = {https://arxiv.org/abs/2510.24654v2},
  note = {Preprint. Version 2, revised 10 February 2026; first posted in 2025}
}

@inproceedings{MeWM,
  author = {Yang, Yijun and Wang, Zhao-Yang and Liu, Qiuping and Sun, Shuwen and Wang, Kang and Chellappa, Rama and Zhou, Zongwei and Yuille, Alan and Zhu, Lei and Zhang, Yu-Dong and Chen, Jieneng},
  title = {Medical World Model},
  booktitle = {Proceedings of the IEEE/CVF International Conference on Computer Vision},
  year = {2025},
  pages = {8319--8329},
  url = {https://openaccess.thecvf.com/content/ICCV2025/html/Yang_Medical_World_Model_ICCV_2025_paper.html}
}

@article{DTGPT,
  author = {Makarov, Nikita and Bordukova, Maria and Quengdaeng, Papichaya and Garger, Daniel and Rodriguez-Esteban, Raul and Schmich, Fabian and Menden, Michael P.},
  title = {Large language models forecast patient health trajectories enabling digital twins},
  journal = {npj Digital Medicine},
  year = {2025},
  volume = {8},
  pages = {588},
  doi = {10.1038/s41746-025-02004-3},
  url = {https://www.nature.com/articles/s41746-025-02004-3}
}

@article{wang2026healthflux,
  author = {Wang, Zirui and Zhang, Odin and Wang, Jiaqi and Jiang, Yijia and Ma, Zijian Carl and Guo, Minghao and Al Dajani, Saleem and Eames, Alec and Moldakozhayev, Alibek and Poganik, Jesse R. and Moqri, Mahdi and Zhai, Ranran and Isakova, Alina and Wu, Yingcheng and Yin, Zhenfei and Cong, Le and Zou, James and Snyder, Michael P. and Ruohola-Baker, Hannele and Gladyshev, Vadim N. and Wyss-Coray, Tony and Ying, Kejun},
  title = {A world model simulates the latent dynamics of human health},
  journal = {medRxiv},
  year = {2026},
  doi = {10.64898/2026.09.19.26363460},
  url = {https://www.medrxiv.org/content/10.64898/2026.09.19.26363460v2},
  note = {Preprint, version 2}
}

@article{BioLORD,
    author = {Remy, François and Demuynck, Kris and Demeester, Thomas},
    title = {BioLORD-2023: semantic textual representations fusing large language models and clinical knowledge graph insights},
    journal = {Journal of the American Medical Informatics Association},
    volume = {31},
    number = {9},
    pages = {1844-1855},
    year = {2024},
    month = {09},
    issn = {1527-974X},
    doi = {10.1093/jamia/ocae029},
    url = {https://doi.org/10.1093/jamia/ocae029},
    eprint = {https://academic.oup.com/jamia/article-pdf/31/9/1844/58868179/ocae029.pdf},
}

@article{SwiGLU,
  title={Glu variants improve transformer},
  author={Shazeer, Noam},
  journal={arXiv preprint arXiv:2002.05202},
  year={2020}
}

@inproceedings{RMSNorm,
    address = "Vancouver, Canada",
    author = "Zhang, Biao and Sennrich, Rico",
    booktitle = "Advances in Neural Information Processing Systems 32",
    url = "https://openreview.net/references/pdf?id=S1qBAf6rr",
    title = "{Root Mean Square Layer Normalization}",
    year = "2019"
}

@article{ClinJEPA,
  title={Clin-JEPA: A Multi-Phase Co-Training Framework for Joint-Embedding Predictive Pretraining on EHR Patient Trajectories},
  author={Yang, Yixuan and Arora, Mehak and Zhang, Ryan and Abed, Baraa and Kim, Junseob and Choudhary, Tilendra and Hassanuzzaman, Md and Zhu, Kevin and Ali, Ayman and Yang, Chengkun and others},
  journal={arXiv preprint arXiv:2605.10840},
  year={2026}
}

@article{LSTM,
  title={Long short-term memory},
  author={Hochreiter, Sepp and Schmidhuber, J{\"u}rgen},
  journal={Neural computation},
  volume={9},
  number={8},
  pages={1735--1780},
  year={1997},
  publisher={MIT press}
}

@article{GRUD,
  title={Recurrent neural networks for multivariate time series with missing values},
  author={Che, Zhengping and Purushotham, Sanjay and Cho, Kyunghyun and Sontag, David and Liu, Yan},
  journal={Scientific reports},
  volume={8},
  number={1},
  pages={6085},
  year={2018},
  publisher={Nature Publishing Group UK, London}
}

@article{SMB,
  title={The patient is not a moving document: A world model training paradigm for longitudinal ehr},
  author={Adam, Irsyad and Chen, Zekai and Laprade, David and Porwal, Shaun and Laub, David and Reinertsen, Erik and Pekis, Arda and Brown, Kevin},
  journal={arXiv preprint arXiv:2601.22128},
  year={2026}
}

@article{EHR-WM,
  title={Forecasting Patient Trajectories from the Electronic Health Records with Action-Conditioned World Models},
  author={Lee, Simon A and Sha, Jiahang Hank and Chung, Soomin and Akamatsu, Kai and Halperin, Eran and Chiang, Jeffrey N},
  journal={arXiv preprint arXiv:2610.23862},
  year={2026}
}

@article{vickers2006decision,
  title={Decision curve analysis: a novel method for evaluating prediction models},
  author={Vickers, Andrew J and Elkin, Elena B},
  journal={Medical Decision Making},
  volume={26},
  number={6},
  pages={565--574},
  year={2006},
  publisher={Sage Publications, Sage CA: Thousand Oaks, CA}
}

@article{noori2026world,
  title={World models for biomedicine},
  author={Noori, Ayush and Fishman, Nic and Fang, Ada and Fesser, Lukas and Zitnik, Marinka},
  journal={Cell},
  volume={189},
  number={19},
  pages={5845--5869},
  year={2026},
  publisher={Elsevier},
  doi={10.1016/j.cell.2026.08.032},
  url={https://doi.org/10.1016/j.cell.2026.08.032}
}

@article{EHRWorld,
  title={EHRWorld: A Patient-Centric Medical World Model for Long-Horizon Clinical Trajectories},
  author={Mu, Linjie and Huang, Zhongzhen and Gu, Yannian and Qin, Shengqian and Zhang, Shaoting and Zhang, Xiaofan},
  journal={arXiv preprint arXiv:2602.03569},
  year={2026}
}

@article{PatientWM,
  title={PatientWM: Towards Generalizable Clinical World Models via Unified Patient States},
  author={Kan, Ziwen and Peng, Jie and Yan, Bo and Hobley, Davis and Zhang, Zheng and Tian, Yu and Chen, Tianlong and Wang, Song},
  journal={arXiv preprint arXiv:2610.17059},
  year={2026}
}

@article{medDreamer,
  title={medDreamer: Model-Based Reinforcement Learning with Latent Imagination on Complex EHRs for Clinical Decision Support},
  author={Xu, Qianyi and Habib, Gousia and Wu, Feng and Perera, Dilruk and Feng, Mengling},
  journal={arXiv preprint arXiv:2505.19785},
  year={2025}
}

@article{SepsisAgent,
  title={Agentifying Patient Dynamics within LLMs through Interacting with Clinical World Model},
  author={Wu, Minghao and Yan, Yuting and Cai, Zhenyang and Ji, Ke and Fang, Chuangsen and Sheng, Ziying and Wang, Xidong and Wang, Rongsheng and Zhang, Hejia and Li, Shuang and Wang, Benyou and Zha, Hongyuan},
  journal={arXiv preprint arXiv:2605.14723},
  year={2026}
}

@misc{GPT2,
  title={Language Models are Unsupervised Multitask Learners},
  author={Radford, Alec and Wu, Jeff and Child, Rewon and Luan, David and Amodei, Dario and Sutskever, Ilya},
  howpublished={OpenAI},
  year={2019}
}

@InProceedings{CLIP,
  title = 	 {Learning Transferable Visual Models From Natural Language Supervision},
  author =       {Radford, Alec and Kim, Jong Wook and Hallacy, Chris and Ramesh, Aditya and Goh, Gabriel and Agarwal, Sandhini and Sastry, Girish and Askell, Amanda and Mishkin, Pamela and Clark, Jack and Krueger, Gretchen and Sutskever, Ilya},
  booktitle = 	 {Proceedings of the 38th International Conference on Machine Learning},
  pages = 	 {8748--8763},
  year = 	 {2021},
  editor = 	 {Meila, Marina and Zhang, Tong},
  volume = 	 {139},
  series = 	 {Proceedings of Machine Learning Research},
  month = 	 {18--24 Jul},
  publisher =    {PMLR},
  url = 	 {https://proceedings.mlr.press/v139/radford21a.html}
}

@inproceedings{iCLIP,
author = {Wei, Yixuan and Cao, Yue and Zhang, Zheng and Peng, Houwen and Yao, Zhuliang and Xie, Zhenda and Hu, Han and Guo, Baining},
title = {iCLIP: Bridging Image Classification and Contrastive Language-Image Pre-training for Visual Recognition},
booktitle = {CVPR 2023},
year = {2023},
month = {June},
url = {https://www.microsoft.com/en-us/research/publication/iclip-bridging-image-classification-and-contrastive-language-image-pre-training-for-visual-recognition/},
}

@InProceedings{Assran_2023_CVPR,
    author    = {Assran, Mahmoud and Duval, Quentin and Misra, Ishan and Bojanowski, Piotr and Vincent, Pascal and Rabbat, Michael and LeCun, Yann and Ballas, Nicolas},
    title     = {Self-Supervised Learning From Images With a Joint-Embedding Predictive Architecture},
    booktitle = {Proceedings of the IEEE/CVF Conference on Computer Vision and Pattern Recognition (CVPR)},
    month     = {June},
    year      = {2023},
    pages     = {15619-15629}
}

@article{bardes2024revisiting,
  title={Revisiting feature prediction for learning visual representations from video},
  author={Bardes, Adrien and Garrido, Quentin and Ponce, Jean and Chen, Xinlei and Rabbat, Michael and LeCun, Yann and Assran, Mahmoud and Ballas, Nicolas},
  journal={arXiv preprint arXiv:2404.08471},
  year={2024}
}

@article{assran2025v,
  title={V-jepa 2: Self-supervised video models enable understanding, prediction and planning},
  author={Assran, Mido and Bardes, Adrien and Fan, David and Garrido, Quentin and Howes, Russell and Muckley, Matthew and Rizvi, Ammar and Roberts, Claire and Sinha, Koustuv and Zholus, Artem and others},
  journal={arXiv preprint arXiv:2506.09985},
  year={2025}
}

@article{MedS-Bench,
  title={Towards evaluating and building versatile large language models for medicine},
  author={Wu, Chaoyi and Qiu, Pengcheng and Liu, Jinxin and Gu, Hongfei and Li, Na and Zhang, Ya and Wang, Yanfeng and Xie, Weidi},
  journal={npj Digital Medicine},
  volume={8},
  number={1},
  pages={58},
  year={2025},
  doi={10.1038/s41746-024-01390-4}
}

@article{ICUGuardian,
  title={A Proactive Longitudinal Clinical Agent for {ICU} Monitoring},
  author={Yang, Qian and Qiu, Pengcheng and Zheng, Qiaoyu and Wang, Kai and Tang, Shanhua and Qiu, Yue and Xie, Weidi and Zhang, Ya and Wu, Chaoyi},
  journal={arXiv preprint arXiv:2611.37906},
  year={2026},
  doi={10.48550/arXiv.2611.37906}
}

\clearpage

\clearpage
\section{Extended Figures}

\begingroup
\setcounter{figure}{0}
\renewcommand{\theHfigure}{extended.\arabic{figure}}
\captionsetup[figure]{name={Extended Data Fig.}}

\begin{figure}[!ht]
    \centering
    \includegraphics[width=\linewidth,height=0.78\textheight,keepaspectratio]{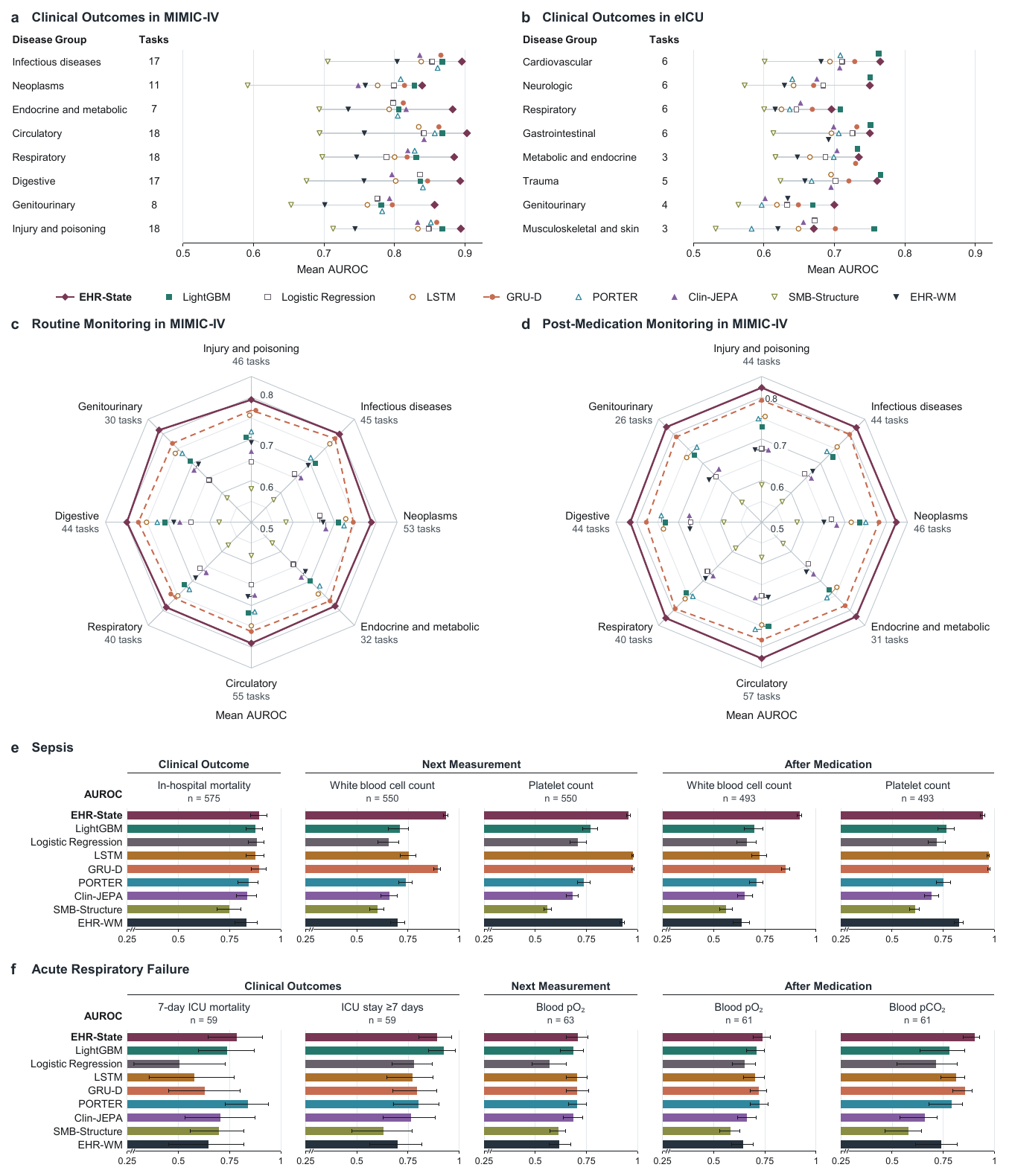}
    \caption{\textbf{Forecasting clinical outcomes and subsequent measurements across disease groups.}
    \textbf{a,b}, Mean AUROC for clinical outcome prediction across eight disease groups in MIMIC-IV (\textbf{a}) and eICU (\textbf{b}). Disease groups were defined by the primary diagnosis in MIMIC-IV and the APACHE admission diagnosis in eICU.
    \textbf{c,d}, Mean AUROC for predicting subsequent measurements during routine monitoring (\textbf{c}) and after medication administration (\textbf{d}) across eight disease groups in MIMIC-IV. For each group and setting, we included only targets with at least ten patients per class.
    \textbf{e,f}, Task-level AUROC for predicting clinical outcomes and subsequent measurements in patients with sepsis (\textbf{e}) and acute respiratory failure (\textbf{f}) in MIMIC-IV.}
    \label{fig:ed-disease}
\end{figure}

\clearpage

\begin{figure}[t]
    \centering
    \includegraphics[width=\linewidth,height=0.78\textheight,
    keepaspectratio]{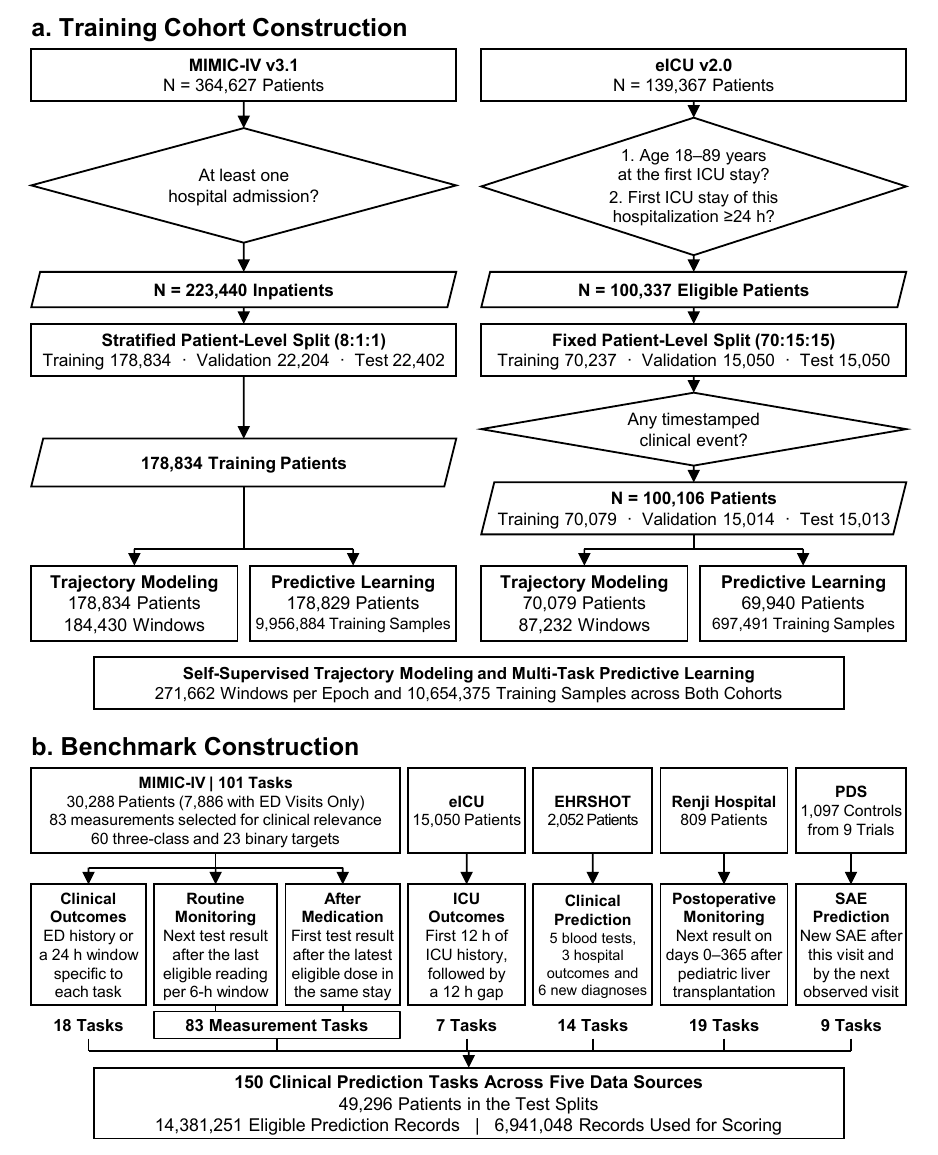}
    \caption{\textbf{Training cohort and benchmark construction.}
    \textbf{a}, Patient eligibility, patient-level partitioning and
    training sample construction for self-supervised trajectory
    modeling and multi-task predictive learning in MIMIC-IV and eICU.
    \textbf{b}, Construction of 150 downstream classification tasks
    across five datasets, including MIMIC-IV, eICU, EHRSHOT,
    the Renji Hospital pediatric liver transplantation cohort
    and nine oncology trials from Project Data Sphere.}
    \label{fig:ed-cohorts}
\end{figure}

\clearpage
\endgroup

\appendix

\makeatletter
\setcounter{figure}{0}
\setcounter{table}{0}

\renewcommand{\fnum@figure}{Supplementary Fig.~\thefigure}
\renewcommand{\fnum@table}{Supplementary Table~\thetable}
\makeatother

\renewcommand{\figref}[1]{Supplementary Fig.~\ref{#1}}
\renewcommand{\tabref}[1]{Supplementary Table~\ref{#1}}

\crefname{figure}{Supplementary Fig.}{Supplementary Figs.}
\Crefname{figure}{Supplementary Fig.}{Supplementary Figs.}
\crefname{table}{Supplementary Table}{Supplementary Tables}
\Crefname{table}{Supplementary Table}{Supplementary Tables}

\clearpage
\section*{Supplementary}

\setcounter{table}{0}
\section{Datasets and task definitions}\label{app:benchmarks_details}

This section provides detailed descriptions of the five evaluation sources introduced in the main text, including their data sources, patient cohorts, and task definitions. Supplementary Table~\ref{tab:cohort_partitions} summarizes the patient-level partitions for all five datasets, and Supplementary Table~\ref{tab:task_taxonomy_summary} provides an overview of all 150 tasks across the five data sources.

\subsection{MIMIC-IV}

We evaluated \modelname on MIMIC-IV~\cite{MIMIC_IV} across 101 tasks. Of these, 18 predict subsequent clinical outcomes from patient history. The remaining 83 predict the next clinical measurement during routine monitoring or after medication administration. All tasks use the fixed patient-level partitions in Supplementary Table~\ref{tab:cohort_partitions}.

\paragraph{Clinical outcomes.}
The 18 clinical outcome tasks draw on task definitions from EHR-Bench~\cite{EHR_Bench} and cover emergency department (ED), inpatient, and intensive care unit (ICU) settings. ED tasks use the history recorded during the ED stay to predict hospitalization, inpatient mortality, ICU transfer within 12 hours, ED reattendance within 3 days, and a composite of inpatient mortality or ICU transfer within 12 hours. Inpatient and ICU tasks use the first 24 hours of the corresponding stay to predict mortality, prolonged stays, or ICU readmission. Hospital readmission tasks use the 24 hours preceding discharge to predict readmission within 30 or 60 days. Each prediction uses the event range specified for that task, and test records with empty input histories are excluded.

\paragraph{Prediction of subsequent clinical measurements.}
Both prediction settings draw from the same 83 measurement targets, comprising 73 hospital laboratory tests and 10 ICU measurements. For post-medication prediction, we linked each measurement to the most recent eligible medication administration in the same hospital admission and selected the first subsequent measurement of each target for that administration. For prediction from observation points, we divided each hospital admission into 6-hour windows and selected the last measurement timestamp without a concurrent drug-exposure event in each window. From each observation point, we selected the first strictly subsequent measurement of each target within the same admission.

In both settings, model inputs end at the prediction anchor. We labeled the target value as low, normal, or high using the reference interval recorded with the hospital laboratory result or the item-specific reference interval for the ICU measurement. A prediction record was included only if the first subsequent measurement had a valid status label. In both settings, 60 of the 83 evaluation targets had three classes (low, normal, and high) and the remaining 23 had two (normal and high).

\subsection{eICU}

We evaluated seven clinical outcome tasks on the eICU~\cite{eICU} database: short-term mortality, long-term mortality, ICU readmission, ICU stays exceeding 3 or 7 days, final hospital discharge disposition, and imminent discharge.

We included the first eligible ICU stay of each hospital admission for patients aged 18--89 years, requiring an ICU stay of at least 24 hours. Input histories comprise the first 12 hours after ICU admission, followed by a 12-hour gap. Short-term mortality and imminent discharge are assessed between 24 and 36 hours after ICU admission, whereas long-term mortality is assessed between 24 and 348 hours. ICU readmission refers to a subsequent ICU stay within the same hospitalization, final hospital discharge disposition represents the final acuity at discharge, and length-of-stay labels indicate whether the ICU stay exceeds 3 or 7 days.

We used the fixed 70:15:15 patient-level training, validation, and test partition reported in Supplementary Table~\ref{tab:cohort_partitions}. Supplementary Table~\ref{tab:eicu_tasks} lists the seven tasks and their test record counts.

\subsection{EHRSHOT}

EHRSHOT~\cite{EHRSHOT} is a longitudinal EHR benchmark constructed from patients at Stanford Medicine. We evaluated 14 of its 15 tasks, excluding chest X-ray finding prediction because \modelname operates on structured EHR events without imaging data. The included tasks comprise five longitudinal clinical status prediction tasks, two hospital operational endpoints, one ICU transfer task, and six new-diagnosis prediction tasks. For every task, the prediction time is the task-specific timestamp supplied by the official EHRSHOT labels, and the input contains all structured, non-demographic events recorded on or before that timestamp.

We used the official EHRSHOT patient partition summarized in Supplementary Table~\ref{tab:cohort_partitions}. Supplementary Table~\ref{tab:ehrshot_tasks} lists the 14 tasks and their test record counts.

\subsection{Clinical Trials}

Clinical-trial records reflect patient selection, follow-up schedules and outcome collection guided by study protocols. To examine whether \modelname transfers to this complementary setting, we constructed a benchmark from nine oncology drug trials in the Project Data Sphere~\cite{PDS} repository. We included control-arm patients with prostate, breast, colorectal, lung, ovarian, pancreatic and unspecified adult solid tumors. The trials and their patient counts are summarized in Supplementary Table~\ref{tab:data_resources_of_PDSBench}.

For each trial, we separately evaluated the model's ability to predict serious adverse events (SAEs) between consecutive observed visits. At the current visit, the model receives the permitted clinical history and predicts whether at least one recorded SAE begins after that visit and by the next observed visit. Labels are based on the recorded onset date and the trial-specific definition of seriousness, and intervals with indeterminate labels are excluded.

\subsection{Pediatric Liver Transplantation Cohort}

We evaluated \modelname in a retrospective cohort of 4,042 pediatric liver transplant recipients treated at Renji Hospital, Shanghai Jiao Tong University School of Medicine, Shanghai, China, with transplant dates ranging from October 21, 2006, to October 21, 2025.

The evaluation covered 19 postoperative laboratory markers spanning five clinical domains: liver and biliary function, coagulation, hematology, renal and metabolic status, and therapeutic drug monitoring. For each marker, the model used the clinical history available at each follow-up anchor to predict whether the next observed measurement during postoperative days 0--365 would fall outside the reference interval applicable to the child's age and sex at the time of measurement.

Recipients were assigned to training, validation, and test sets in a 70:10:20 ratio (2,826, 407, and 809 recipients, respectively; Supplementary Table~\ref{tab:cohort_partitions}), with all records from each recipient assigned to the same partition. Supplementary Table~\ref{tab:renji_tasks} lists the 19 laboratory markers grouped by clinical domain and their test record counts.

\section{Experimental configuration}\label{app:model_details}

\subsection{Model architecture}

Supplementary Table~\ref{tab:model_architecture_details} summarizes the architecture and parameter counts of \modelname, where the encoder subtotal covers the structured event encoder and causal Transformer backbone while the frozen BioLORD embedding lookup table and shared linear projection are listed separately. During multi-task predictive learning, the 768-dimensional linear projection aligns the 2,048-dimensional patient state $\mathbf{s}_t$ with fixed BioLORD label embeddings, whereas downstream linear probes operate directly on the frozen 2,048-dimensional encoder representations.

\subsection{Training and evaluation settings}

Supplementary Tables~\ref{tab:training_configuration} and~\ref{tab:objective_configuration} summarize the optimization, batching, checkpoint-selection, and objective hyperparameters across self-supervised trajectory modeling, multi-task predictive learning, and downstream linear probing. Multi-task predictive learning was initialized from the final trajectory-modeling checkpoint (update 2,285), and the validation-selected checkpoint at update 25,000 of the second stage was used for all downstream evaluations. Downstream $\ell_2$-regularized linear classifiers were fitted with L-BFGS across five random seeds (42--46) using local training labels, with regularization strength selected by validation AUROC.

\section{Statistical analysis}\label{app:statistical_analysis}

Model discrimination was evaluated on held-out test splits using AUROC and AUPRC. For the 60 three-class measurement targets in MIMIC-IV (low, normal, and high), AUROC and AUPRC (computed as average precision) were macro-averaged across the three one-versus-rest comparisons. For the 23 binary measurement targets, a high result was the positive class. For each of the 83 targets, we averaged each metric across the two prediction settings with equal weights after averaging over seeds within each setting. The other 67 tasks were each evaluated in one setting. We ranked models using unrounded task-level scores.

For prediction of subsequent measurements in MIMIC-IV (Fig.~\ref{fig:observation-labs}, \ref{fig:medication-labs}), we compared \modelname with each baseline using two-sided paired Wald tests with patient-clustered standard errors. For both panels, we estimated standard errors directly from patient-level influence functions averaged across five seeds and 83 targets. We applied Holm correction separately across the 16 comparisons in each panel (eight baselines for each of AUROC and AUPRC), with *** denoting Holm-adjusted $P < 0.001$. In both panels, bars show the mean across 83 targets and five random seeds (42--46), with equal weight assigned to each target and seed. We estimated percentile 95\% confidence intervals using 10,000 valid patient-level bootstrap replicates. Patients were sampled with replacement from the 12,327 unique patients contributing to either setting, with the same resampling weights applied across all models, targets, seeds and settings. Replicates in which any outcome class was absent for any target in either setting were redrawn.

For the 150 tasks in Supplementary Data~2,\textsuperscript{\ref{fn:suppdata2}} we used the same paired Wald tests. We averaged patient-level influence contributions across seeds and settings using the same weights as for the scores, assigning zero to a patient absent from a setting. We estimated the variance of each difference by multiplying the sum of squared patient contributions by $G/(G-1)$, where $G$ is the number of distinct patients. In this post hoc analysis, we applied Holm correction across all 1,980 tests (two metrics, eight comparators for 108 in-domain tasks and three for 42 external tasks) and separately within each of the six task categories. A significant lead required a higher score and adjusted $P<0.05$ against every comparator. In a sensitivity analysis, we excluded nine tasks with fewer than ten patients in any class in any setting and retained the original adjusted $P$ values. For the 83 measurement targets, we also applied Holm correction within each setting (1,328 tests) and across both settings (2,656 tests).

For Fig.~\ref{fig:time-to-test}, we used seed~42 and the same 41 targets with at least 20 scored records per class in each of the 12 intervals.

In the Renji cohort (Fig.~\ref{fig:renji-markers}), we used two-sided Wilcoxon signed-rank tests paired across the 19 laboratory markers, with Holm correction across six comparisons (Clin-JEPA, SMB-Structure, and EHR-WM, each for AUROC and AUPRC). In the boxplots of Fig.~\ref{fig:renji-markers}, boxes span the interquartile range (25th--75th percentiles), horizontal bars denote medians, and whiskers extend to the observed minimum and maximum values across the 19 markers (all within $1.5\times\mathrm{IQR}$).

For EHRSHOT blood test abnormality prediction metrics (Fig.~\ref{fig:ehrshot-labs}), percentile 95\% confidence intervals were estimated from 2,500 patient-level bootstrap replicates. For EHRSHOT new diagnoses (Fig.~\ref{fig:ehrshot-diagnoses}), 1-year cumulative incidence was estimated using the Aalen--Johansen estimator with death as a competing event, and pointwise 95\% confidence bands were obtained from 10,000 patient-level bootstrap replicates. For first recorded SAE capture (Fig.~\ref{fig:trial-sae-capture}), 95\% confidence intervals were obtained from 10,000 trial-stratified patient-level bootstrap replicates. Statistical significance was defined as $P < 0.05$ after multiple-testing correction where applicable.

\begin{table}[t]
\centering
\caption{Patient counts by split across the five clinical data sources.}
\label{tab:cohort_partitions}
\small
\renewcommand{\arraystretch}{1.12}
\begin{threeparttable}
\begin{tabularx}{\textwidth}{X r r r}
\toprule
\textbf{Dataset} & \textbf{Training} & \textbf{Validation} & \textbf{Test} \\
\midrule
\rowcolor{gray!10}\multicolumn{4}{l}{\textit{In-domain cohorts}} \\
\hspace{1em}MIMIC-IV                        & 242,312 & 30,209 & 30,288 \\
\hspace{1em}eICU                            &  70,237 & 15,050 & 15,050 \\
\rowcolor{gray!10}\multicolumn{4}{l}{\textit{External transfer cohorts}} \\
\hspace{1em}EHRSHOT                         &   2,140 &  2,046 &  2,052 \\
\hspace{1em}Pediatric liver transplantation &   2,826 &    407 &    809 \\
\hspace{1em}Clinical trials                 &   8,803 &  1,104 &  1,097 \\
\bottomrule
\end{tabularx}
\begin{tablenotes}[flushleft]
\footnotesize
\item[] Note: MIMIC-IV includes 79,369 ED-only patients without inpatient admissions who were excluded from Stage~1 and Stage~2 parameter updates (139 in Stage~2 validation) and used only in downstream ED tasks.
\end{tablenotes}
\end{threeparttable}
\end{table}

\begin{table}[t]
\centering
\caption{Summary of the 150 evaluation tasks, prediction cutoffs, representative targets, and test record counts across the five clinical data sources.}
\label{tab:task_taxonomy_summary}
\small
\renewcommand{\arraystretch}{1.15}
\begin{tabularx}{\textwidth}{>{\raggedright\arraybackslash}p{0.23\textwidth} r >{\raggedright\arraybackslash}p{0.22\textwidth} >{\raggedright\arraybackslash}X r}
\toprule
\textbf{Task group} & \textbf{Tasks} & \textbf{Prediction cutoff} & \textbf{Representative targets} & \textbf{Test records} \\
\midrule
\rowcolor{gray!10}\multicolumn{5}{l}{\textit{MIMIC-IV (30,288 test patients; 101 tasks)}} \\
\hspace{0.8em}Clinical outcomes & 18 & ED stay, 24~h post-admission, or 24~h pre-discharge & In-hospital mortality, 12-h ICU transfer, prolonged stay, 30-/60-day readmission & 492,959 \\
\hspace{0.8em}Routine monitoring & \multirow{2}{*}[-25pt]{83} & Last non-medication reading per 6-h window & Next measurement status (e.g., creatinine, platelet count, blood $\mathrm{pO_2}$, potassium) & 8,991,518 \\
\hspace{0.8em}After medication & & Latest eligible medication administration & First post-dose status (e.g., PTT, glucose, blood $\mathrm{pCO_2}$, vancomycin) & 3,936,709 \\
\rowcolor{gray!10}\multicolumn{5}{l}{\textit{eICU (15,050 test patients; 7 tasks)}} \\
\hspace{0.8em}ICU clinical outcomes & 7 & First 12~h after ICU admission (12-h gap) & Short-/long-term mortality, ICU stay $>$3 or $>$7~d, ICU readmission, discharge disposition & 122,094 \\
\rowcolor{gray!10}\multicolumn{5}{l}{\textit{EHRSHOT (2,052 test patients; 14 tasks)}} \\
\hspace{0.8em}Upcoming lab results & 5 & Pre-test clinical history & Anemia, thrombocytopenia, hyperkalemia, hyponatremia, hypoglycemia & 340,413 \\
\hspace{0.8em}Operational outcomes & 2 & Admission or discharge anchor & Prolonged length of stay, 30-day readmission & 4,384 \\
\hspace{0.8em}Acute deterioration & 1 & Admission anchor & ICU transfer & 2,037 \\
\hspace{0.8em}New diagnoses (1~yr) & 6 & Hospital discharge & Acute myocardial infarction, pancreatic cancer, hypertension, hyperlipidemia, lupus, celiac disease & 11,387 \\
\rowcolor{gray!10}\multicolumn{5}{l}{\textit{Pediatric liver transplantation, Renji Hospital (809 test patients; 19 tasks)}} \\
\hspace{0.8em}Postoperative lab status & 18 & Before each test date (days 0--365 post-transplant) & Age-/sex-specific abnormality across liver, coagulation, hematology, renal, and metabolic markers & 445,467 \\
\hspace{0.8em}Drug concentration & 1 & Before each test date (days 0--365 post-transplant) & Tacrolimus outside the applicable range & 21,503 \\
\rowcolor{gray!10}\multicolumn{5}{l}{\textit{Oncology clinical trials, Project Data Sphere (1,097 test participants; 9 tasks)}} \\
\hspace{0.8em}Visit-interval safety & 9 & Scheduled trial visit (until next visit) & Serious adverse event onset across nine Phase~III solid-tumor trials & 12,780 \\
\midrule
\textbf{Total} & \textbf{150} & \multicolumn{2}{l}{\footnotesize\textbf{5 clinical data sources (49,296 held-out test patients)}} & \textbf{14,381,251} \\
\bottomrule
\end{tabularx}
\end{table}

\begin{table}[t]
\centering
\caption{The seven clinical outcome tasks evaluated in eICU.}
\label{tab:eicu_tasks}
\small
\renewcommand{\arraystretch}{1.12}
\begin{tabularx}{\textwidth}{X r}
\toprule
\textbf{Clinical outcome task} & \textbf{Test records} \\
\midrule
\rowcolor{gray!10}\multicolumn{2}{l}{\textit{Clinical outcomes}} \\
\hspace{1em}Short-term mortality (ICU or hospital) & 17,442 \\
\hspace{1em}Long-term mortality & 17,442 \\
\hspace{1em}ICU readmission & 17,442 \\
\hspace{1em}ICU length of stay over 3 days & 17,442 \\
\hspace{1em}ICU length of stay over 7 days & 17,442 \\
\hspace{1em}Final hospital discharge disposition & 17,442 \\
\hspace{1em}Imminent discharge & 17,442 \\
\bottomrule
\end{tabularx}
\end{table}

\begin{table}[t]
\centering
\caption{The 14 tasks evaluated in EHRSHOT.}
\label{tab:ehrshot_tasks}
\small
\renewcommand{\arraystretch}{1.12}
\begin{tabularx}{\textwidth}{X r}
\toprule
\textbf{Category / task} & \textbf{Test records} \\
\midrule
\rowcolor{gray!10}\multicolumn{2}{l}{\textit{Longitudinal clinical status prediction}} \\
\hspace{1em}Anemia prediction & 57,951 \\
\hspace{1em}Thrombocytopenia prediction & 56,165 \\
\hspace{1em}Hyperkalemia prediction & 63,376 \\
\hspace{1em}Hyponatremia prediction & 64,917 \\
\hspace{1em}Hypoglycemia prediction & 98,004 \\
\rowcolor{gray!10}\multicolumn{2}{l}{\textit{Hospital operational endpoints}} \\
\hspace{1em}Long hospital length of stay & 2,195 \\
\hspace{1em}30-day hospital readmission & 2,189 \\
\rowcolor{gray!10}\multicolumn{2}{l}{\textit{Mortality and acute deterioration}} \\
\hspace{1em}ICU transfer prediction & 2,037 \\
\rowcolor{gray!10}\multicolumn{2}{l}{\textit{Risk of new disease onset}} \\
\hspace{1em}Hypertension prediction & 1,258 \\
\hspace{1em}Hyperlipidemia prediction & 1,317 \\
\hspace{1em}Acute myocardial infarction prediction & 2,127 \\
\hspace{1em}Celiac disease prediction & 2,222 \\
\hspace{1em}Lupus prediction & 2,243 \\
\hspace{1em}Pancreatic cancer prediction & 2,220 \\
\bottomrule
\end{tabularx}
\end{table}

\begin{table}[t]
\centering
\caption{Data resources of the oncology clinical trial evaluation.}
\label{tab:data_resources_of_PDSBench}
\small
\renewcommand{\arraystretch}{1.12}
\begin{tabularx}{\textwidth}{l l X r}
\toprule
\textbf{Trial ID} & \textbf{Registry ID} & \textbf{Cancer type} & \textbf{Patients} \\
\midrule
\rowcolor{gray!10}\multicolumn{4}{l}{\textit{Project Data Sphere oncology trials}} \\
102 & \href{https://clinicaltrials.gov/study/NCT00657904}{NCT00657904} & Prostate & 1,645 \\
103 & \href{https://clinicaltrials.gov/study/NCT00626548}{NCT00626548} & Prostate & 673 \\
105 & \href{https://clinicaltrials.gov/study/NCT00673205}{NCT00673205} & Prostate & 1,805 \\
118 & \href{https://clinicaltrials.gov/study/NCT00312208}{NCT00312208} & Breast & 1,649 \\
119 & \href{https://clinicaltrials.gov/study/NCT00694382}{NCT00694382} & Colorectal, lung, ovarian, pancreas, unspecified adult solid tumor & 1,604 \\
121 & \href{https://clinicaltrials.gov/study/NCT00321620}{NCT00321620} & Prostate & 756 \\
122 & \href{https://clinicaltrials.gov/study/NCT00321464}{NCT00321464} & Breast & 756 \\
127 & \href{https://clinicaltrials.gov/study/NCT00174655}{NCT00174655} & Breast & 994 \\
128 & \href{https://clinicaltrials.gov/study/NCT00275210}{NCT00275210} & Colorectal & 1,122 \\
\bottomrule
\end{tabularx}
\end{table}

\begin{table}[t]
\centering
\caption{Prediction of abnormal test results after pediatric liver transplantation. For each marker, the task was to predict whether the next observed measurement during postoperative days 0--365 would fall outside its applicable reference interval. Counts are the numbers of eligible prediction records in the test set.}
\label{tab:renji_tasks}
\small
\renewcommand{\arraystretch}{1.12}
\begin{tabularx}{\textwidth}{X r}
\toprule
\textbf{Clinical domain / laboratory marker} & \textbf{Test records} \\
\midrule
\rowcolor{gray!10}\multicolumn{2}{l}{\textit{Liver and biliary function}} \\
\hspace{1em}Alanine aminotransferase & 28,966 \\
\hspace{1em}Aspartate aminotransferase & 28,940 \\
\hspace{1em}Alkaline phosphatase & 28,535 \\
\hspace{1em}Gamma-glutamyl transferase & 28,581 \\
\hspace{1em}Total bilirubin & 28,869 \\
\hspace{1em}Direct bilirubin & 26,739 \\
\hspace{1em}Bile acids & 23,596 \\
\hspace{1em}Albumin & 28,815 \\
\hspace{1em}Total protein & 28,785 \\
\rowcolor{gray!10}\multicolumn{2}{l}{\textit{Coagulation}} \\
\hspace{1em}Prothrombin time & 9,984 \\
\hspace{1em}International normalized ratio & 8,553 \\
\rowcolor{gray!10}\multicolumn{2}{l}{\textit{Hematology}} \\
\hspace{1em}Hemoglobin & 26,758 \\
\hspace{1em}Platelet count & 26,669 \\
\hspace{1em}White blood cell count & 26,753 \\
\hspace{1em}Neutrophil percentage & 26,374 \\
\rowcolor{gray!10}\multicolumn{2}{l}{\textit{Renal and metabolic status}} \\
\hspace{1em}Creatinine & 26,399 \\
\hspace{1em}Uric acid & 19,524 \\
\hspace{1em}Glucose & 22,627 \\
\rowcolor{gray!10}\multicolumn{2}{l}{\textit{Therapeutic drug monitoring}} \\
\hspace{1em}Tacrolimus concentration & 21,503 \\
\bottomrule
\end{tabularx}
\end{table}

\begin{table}[t]
\centering
\caption{Architecture and parameter counts of \modelname.}
\label{tab:model_architecture_details}
\small
\renewcommand{\arraystretch}{1.12}
\begin{tabularx}{\textwidth}{X r}
\toprule
\textbf{Parameter} & \textbf{Setting} \\
\midrule
\rowcolor{gray!10}\multicolumn{2}{l}{\textit{Parameter counts}} \\
\hspace{1em}Total model parameters & 1.2B \\
\rowcolor{gray!10}\multicolumn{2}{l}{\textit{Backbone and projection dimensions}} \\
\hspace{1em}BioLORD component embedding dimension & 768 \\
\hspace{1em}Encoder hidden size & 2,048 \\
\hspace{1em}Linear projection dimension & 768 \\
\hspace{1em}Transformer layers & 24 \\
\hspace{1em}Query attention heads & 32 \\
\hspace{1em}Key/value attention heads & 16 \\
\hspace{1em}Attention head dimension & 64 \\
\hspace{1em}SwiGLU intermediate dimension & 5,461 \\
\hspace{1em}Dropout & 0.0 \\
\hspace{1em}Continuous-time RoPE base & 10,000 \\
\rowcolor{gray!10}\multicolumn{2}{l}{\textit{Structured event encoding}} \\
\hspace{1em}Frequencies per numeric feature & 48 \\
\hspace{1em}Frequency initialization scale & 0.01 \\
\hspace{1em}Numeric embedding dimension & 24 \\
\hspace{1em}Event category vocabulary size & 16 \\
\bottomrule
\end{tabularx}
\end{table}

\begin{table}[t]
\centering
\caption{Configuration for self-supervised trajectory modeling, multi-task predictive learning, and downstream linear probing.}
\label{tab:training_configuration}
\small
\renewcommand{\arraystretch}{1.12}
\begin{threeparttable}
\begin{tabularx}{\textwidth}{X c c c}
\toprule
\textbf{Setting} & \textbf{Trajectory modeling} & \textbf{Predictive learning} & \textbf{Linear probing} \\
\midrule
\rowcolor{gray!10}\multicolumn{4}{l}{\textit{Optimization}} \\
\hspace{1em}Trainable modules & Encoder, heads & Encoder, linear projection & Linear head \\
\hspace{1em}Optimizer & AdamW & AdamW & L-BFGS \\
\hspace{1em}Peak learning rate & $10^{-4}$ & $5\times10^{-6}$ / $2.5\times10^{-6}$$^{\ast}$ & -- \\
\hspace{1em}Regularization & Weight decay 0.01 & Weight decay 0.01 & Validation-tuned $\ell_2$ \\
\hspace{1em}Precision & BF16 & BF16 & Frozen \\
\rowcolor{gray!10}\multicolumn{4}{l}{\textit{Batching and schedule}} \\
\hspace{1em}Max input events & 24,576 & 8,192 & Pre-cutoff \\
\hspace{1em}GPU microbatch & $\le$24,576 events & $\le$24,576 events$^{\dagger}$ & -- \\
\hspace{1em}Training budget & 5 epochs (2,285 updates) & 1 epoch (25,549 updates) & Per task \\
\hspace{1em}Training GPUs & 32 & 64 & -- \\
\hspace{1em}Random seeds & 42 & 42 & 42--46 \\
\bottomrule
\end{tabularx}
\begin{tablenotes}[flushleft]
\footnotesize
\item[] $^{\ast}$$5\times10^{-6}$ for encoder weights, input embeddings, and linear projection, and $2.5\times10^{-6}$ for normalization parameters and biases. $^{\dagger}$Up to 256 histories per GPU. 
\end{tablenotes}
\end{threeparttable}
\end{table}

\begin{table}[t]
\centering
\caption{Objective-specific hyperparameters for self-supervised trajectory modeling.}
\label{tab:objective_configuration}
\small
\renewcommand{\arraystretch}{1.12}
\begin{tabularx}{\textwidth}{X r}
\toprule
\textbf{Setting} & \textbf{Value} \\
\midrule
\rowcolor{gray!10}\multicolumn{2}{l}{\textit{Loss weights}} \\
\hspace{1em}Event prediction loss weight & 1.0 \\
\hspace{1em}Interval prediction loss weight & 1.0 \\
\hspace{1em}Value--unit equivalence loss weight & 0.005 \\
\hspace{1em}Future-value ranking loss weight & 0.05 \\
\rowcolor{gray!10}\multicolumn{2}{l}{\textit{Value--unit equivalence learning}} \\
\hspace{1em}Expressions per equivalence set & 8 \\
\hspace{1em}Equivalence sets per scheduled update (all GPUs) & 128 \\
\hspace{1em}Scheduled updates with equivalence supervision & 167 \\
\hspace{1em}Embedding distribution temperature & 0.1 \\
\hspace{1em}Target distribution temperature & 1.0 \\
\hspace{1em}Cross-family distance penalty & 20.0 \\
\rowcolor{gray!10}\multicolumn{2}{l}{\textit{Future-value ranking}} \\
\hspace{1em}Ranking groups per update (all GPUs) & 16 \\
\hspace{1em}Distinct sequences per ranking group & 32 \\
\hspace{1em}Ordinal value strata per ranking group & 8 \\
\hspace{1em}Future-measurement selection horizon & 48 hours \\
\hspace{1em}Representation distribution temperature & 0.1 \\
\hspace{1em}Target distribution temperature & 1.0 \\
\hspace{1em}Sequences sampled per value stratum & 4 \\
\hspace{1em}Maximum history length before the query & 4,095 \\
\bottomrule
\end{tabularx}
\end{table}

\end{document}